\documentclass{article}
\usepackage{times}
\usepackage[T1]{fontenc}
\newif\ifshowtmp
\showtmptrue

\ifshowtmp
    \newcommand{\todom}[1]{{\color{usccardinal}{(todo minor: #1)}}}
    \newcommand{\todo}[1]{\textcolor{red}{(TODO: #1)}}

    \newcommand{\tocheck}[1]{{\color{red}{(TO CHECK: #1)}}}

	\newcommand{\T}[1]{{\color{usccardinal}{#1}}}

    \newcommand{\instruct}[1]{}

    \makeatletter
    \def\w#1 {\T{#1}~}
    \makeatother

\else
    \newcommand{\todom}[1]{}
    \newcommand{\tocheck}[1]{}
	
	\newcommand{\T}{}
    
	\newcommand{\todo}[1]{}

    \newcommand{\instruct}[1]{}

    \newcommand{\w}{}
\fi

\newcommand{\todoLessImportant}[1]{}
\newcommand{\removeForSavingSpace}[1]{}

\newif\ifPPT
\PPTtrue

\newif\ifshowstruct
\showstructtrue
\showstructfalse

\ifshowstruct
	\newcommand{\tstructz}[1]{[#1] }
\else
	\newcommand{\tstructz}[1]{}
\fi

\label{packages}
\usepackage{mfirstuc}
\usepackage{graphicx}
\usepackage{subcaption}
\usepackage{caption}

\usepackage{multirow}
\usepackage{multicol}
\usepackage{array}
\usepackage{booktabs}

\usepackage{amsmath}
\usepackage{amssymb, graphicx, url, mathtools}
\usepackage[numbers]{natbib}
\usepackage[overload]{empheq}

\usepackage{footnote}
\makesavenoteenv{tabular}
\makesavenoteenv{table}
\usepackage{pdfpages}
\usepackage{textcomp}
\usepackage{chngcntr}
\usepackage{verbatim}

\usepackage{xparse,calc}
\usepackage{afterpage}
\usepackage{comment}

\usepackage{cleveref}

\label{Command}

\usepackage{amsthm}
\theoremstyle{plain}

\newtheorem{definition}{Definition}

\counterwithin*{question}{section}

\crefname{todo}{TODO}{TODO}

\makeatletter
\newcommand{\dummylabel}[2]{\def\@currentlabel{#2}\label[td]{#1}}
\makeatother

\usepackage{thmtools} 
\usepackage{thm-restate}

\usepackage{xstring}

\newcolumntype{+}{>{\global\let\currentrowstyle\relax}}
\newcolumntype{Y}{>{\currentrowstyle}}\label{key}
\newcolumntype{-}{>{\currentrowstyle}}

\newcommand{\breakingcomma}{
  \begingroup\lccode`~=`,
  \lowercase{\endgroup\expandafter\def\expandafter~\expandafter{~\penalty0 }}
}

\DeclareFontFamily{U}{mathx}{\hyphenchar\font45}
\DeclareFontShape{U}{mathx}{m}{n}{<-> mathx10}{}
\DeclareSymbolFont{mathx}{U}{mathx}{m}{n}
\DeclareMathAccent{\widebar}{0}{mathx}{"73}

\label{Settings}

\usepackage{makecell}

\crefname{equation}{eq.}{eqs.}
\Crefname{equation}{Eq.}{Eqs.}
\Crefname{Section}{Sec.}{Sec.}

\newcommand{\reftodo}[1]{\todo{cref}}

\newcommand{\Creftodo}[1]{\todo{cref}}
\newcommand{\creftodo}[1]{\todo{cref}}
\newcommand{\citetodo}[1]{\todo{cite}}

\newcommand{\Creftd}[1]{\todo{cref}}
\newcommand{\creftd}[1]{\todo{cref}}
\newcommand{\citetd}[1]{\todo{cite}}

\usepackage[export]{adjustbox}

\usepackage{xcolor}
\definecolor{bluemy}{HTML}{1f77b4}

\usepackage{enumitem}

    \usepackage{xr}
    \makeatletter
    \newcommand*{\addFileDependency}[1]{
      \typeout{(#1)}
      \@addtofilelist{#1}
      \IfFileExists{#1}{}{\typeout{No file #1.}}
    }
    \makeatother

\usepackage{letltxmacro}

\NewDocumentCommand{\indicatorFunction}{ O{} }{ {\mathbbm{1} }_{\{#1\}} }

\makeatletter
\def\widebreve{\mathpalette\wide@breve}
\def\wide@breve#1#2{\sbox\z@{$#1#2$}%
     \mathop{\vbox{\m@th\ialign{##\crcr
\kern0.08em\brevefill#1{0.8\wd\z@}\crcr\noalign{\nointerlineskip}%
                    $\hss#1#2\hss$\crcr}}}\limits}
\def\brevefill#1#2{$\m@th\sbox\tw@{$#1($}%
  \hss\resizebox{#2}{\wd\tw@}{\rotatebox[origin=c]{90}{\upshape(}}\hss$}
\makeatletter

\usepackage{bbm}

\usepackage{accents}

\usepackage[makeroom]{cancel}

\usepackage{pifont}

\definecolor{blueMy}{HTML}{1f77b4}
\definecolor{orangeMy}{HTML}{ff7f0e}
\definecolor{greenMy}{HTML}{2ca02c}
\definecolor{redMy}{HTML}{d62728}
\definecolor{purpleMy}{HTML}{9467bd}
\definecolor{brownMy}{HTML}{8c564b}
\definecolor{usccardinal}{rgb}{0.6, 0.0, 0.0}

\usepackage{makecell}

\usepackage{colortbl}
\definecolor{oursblue}{HTML}{0F57D7}
\usepackage{xspace}
\NewDocumentCommand{\ourMethodFull}{}{Bias-Optimal Neural Universal Search\xspace}
\NewDocumentCommand{\ourMethod}{}{BONUS\xspace}
\usepackage{tikz}
\usepackage{algorithm,algpseudocode,a4wide}
\makeatletter
\let\fs@ruled@orig\fs@ruled
\def\fs@ruled{\fs@ruled@orig
  \def\@fs@pre{{\normalcolor\hrule height.8pt depth0pt}\kern2pt}%
  \def\@fs@mid{\kern2pt{\normalcolor\hrule}\kern2pt}%
  \def\@fs@post{\kern2pt{\normalcolor\hrule}\relax}}
\makeatother
\graphicspath{{content/}}
\usepackage{placeins}
\newcommand{\ours}{\ourMethod}
\usepackage[most]{tcolorbox}
\tcbuselibrary{listings}
\definecolor{pframe}{HTML}{CCD5DC}\definecolor{ptitle}{HTML}{EFF3F6}\definecolor{ptext}{HTML}{1F2933}
\tcbset{chatbox/.style={enhanced, breakable, listing only, colback=white, colframe=pframe, boxrule=0.5pt, arc=1.5pt,
  colbacktitle=ptitle, coltitle=ptext, titlerule=0.5pt, fonttitle=\bfseries\small, toptitle=1.5pt, bottomtitle=1.5pt, lefttitle=8pt,
  left=8pt, right=8pt, top=5pt, bottom=5pt, before skip=6pt, after skip=4pt}}
\lstdefinestyle{promptbase}{basicstyle=\ttfamily\footnotesize, breaklines=true,
  breakatwhitespace=false, columns=fullflexible, keepspaces=true, showstringspaces=false, upquote=true,
  aboveskip=0pt, belowskip=0pt, postbreak={}, breakindent=0pt}

\definecolor{pvar}{HTML}{1F5FA8}
\lstdefinestyle{userlst}{style=promptbase, escapeinside={(*}{*)}, moredelim=[is][\color{pvar}]{@}{@}}
\newtcblisting{userbox}[1]{chatbox, title={#1}, listing options={style=userlst}}
\newtcolorbox{sidenote}{enhanced, colback=ptitle, boxrule=0pt, frame hidden, arc=0pt, borderline west={1.5pt}{0pt}{pframe},
  left=8pt, right=6pt, top=3pt, bottom=3pt, before skip=3pt, after skip=8pt, fontupper=\footnotesize}
\newcommand{\swordpic}[3]{\begin{tikzpicture}[x=#1,y=#1,rotate=#2,baseline=(current bounding box.south),line join=round]
  \pgfmathsetmacro\swBlade{0.025+0.047*#3}\pgfmathsetmacro\swTip{0.72*\swBlade}
  \pgfmathsetmacro\swGuardL{0.21+0.04*#3}\pgfmathsetmacro\swGuardT{0.035+0.05*#3}
  \pgfmathsetmacro\swGrip{0.018+0.024*#3}\pgfmathsetmacro\swPommel{0.04+0.028*#3}
  \fill (0,1) -- (\swTip,0.80) -- (\swBlade,0.36) -- (-\swBlade,0.36) -- (-\swTip,0.80) -- cycle;
  \fill[rounded corners=0.4*\swGuardT*#1] (-\swGuardL,0.37-\swGuardT) rectangle (\swGuardL,0.37);
  \fill (-\swGrip,0.09) rectangle (\swGrip,0.375-\swGuardT);
  \fill (0,\swPommel) circle (\swPommel);
\end{tikzpicture}}
\newcommand{\corrmark}{\kern0.07em\raisebox{0.20em}{\smash{\swordpic{0.8em}{180}{0.53}}}}
\begin{document}

\def\odt{{\textstyle{1\over 2}}}
\def\maxarg{\mathop{\rm maxarg}}
\def\minarg{\mathop{\rm minarg}}
\counterwithin{theorem}{section}
\counterwithin{lemma}{section}
\counterwithin{corollary}{section}
\newtheorem{conjecture}{Conjecture}[section]
\counterwithin{example}{section}
\counterwithin{definition}{section}
\newtheorem{postulate}{Postulate}[section]
\newtheorem{observation}{Observation}[section]
\newtheorem{method}{Method}[section]
\newtheorem{procedure}{Procedure}[section]
\renewcommand\floatpagefraction{1.0}

\iffalse
\section*{-----Setting}
\fi

\iffalse
\subsection*{Comment}
\fi
\ifshowtmp
    \newcommand{\yuhui}[1]{\textcolor{teal}{(\textbf{Yuhui}: #1)}}
    \newcommand{\yifan}[1]{\textcolor{olive!85!black}{(\textbf{Yifan}: #1)}}
    \newcommand{\yanning}[1]{\textcolor[HTML]{D6336C}{(\textbf{Yanning}: #1)}}
    \newcommand{\wenyi}[1]{\textcolor{orange}{(\textbf{Wenyi:} #1)}}
    \newcommand{\firas}[1]{\textcolor{cyan}{(\textbf{Firas:} #1)}}
    \newcommand{\juergen}[1]{\textcolor{red}{(\textbf{Juergen}: #1)}}
\else
    \newcommand{\yanning}[1]{}
    \newcommand{\yifan}[1]{}
    \newcommand{\yuhui}[1]{}
    \newcommand{\wenyi}[1]{}
    \newcommand{\firas}[1]{}
    \newcommand{\juergen}[1]{}    
\fi

\iffalse
\subsection*{Notation and formatting for the algorithm boxes}
\fi
\newcommand{\medstar}{{\mathbin{\scalebox{0.45}{$\bigstar$}}}}
\NewDocumentCommand{\select}{}{}
\NewDocumentCommand{\LargeLanguageModelGuidedLevinSearch}{}{Large Language Model-Guided Levin Search}

\NewDocumentCommand{\problem}{}{ p }
\NewDocumentCommand{\problemSet}{}{ \mathcal{P} }
\NewDocumentCommand{\seq}{}{ {x} }
\NewDocumentCommand{\seqSpace}{}{ \mathcal{X} }
\NewDocumentCommand{\solution}{}{ x^{*}_{\problem} }
\NewDocumentCommand{\seqLen}{ O{\seq} }{ l(#1) }
\NewDocumentCommand{\seqEmpty}{}{ \varnothing }
\NewDocumentCommand{\seqRoot}{}{ \seqEmpty }
\NewDocumentCommand{\seqSet}{}{ \widehat{\mathcal{X}} }
\NewDocumentCommand{\aSpace}{}{ \mathcal{A} }

\NewDocumentCommand{\phase}{}{ i }
\NewDocumentCommand{\nPhase}{}{ I }
\NewDocumentCommand{\budgetTotal}{ O{\phase} }{ \IfBlankTF{#1}{T^{\rm total}}{T^{\rm total}_{#1}} }
\NewDocumentCommand{\budgetGlobal}{ O{\phase} }{ \budgetTotal[#1] }

\NewDocumentCommand{\biasProb}{ O{} O{} O{} }{ P( #1 | \problem #3 #2 ) }
\NewDocumentCommand{\budgetProbFn}{}{ \textsc{LLM} }

\NewDocumentCommand{\state}{O{\seq}}{ \IfBlankTF{#1}{s^{\rm exe}}{s^{\rm exe}_{#1}} }
\NewDocumentCommand{\stateAfter}{O{\seq}}{ \IfBlankTF{#1}{\widetilde{s}^{\rm exe}}{\widetilde{s}^{\rm exe}_{#1}} }
\NewDocumentCommand{\stateLLM}{O{\seq}}{ \IfBlankTF{#1}{s^{\rm LLM}}{s^{\rm LLM}_{#1}} }
\NewDocumentCommand{\stateLLMAfter}{O{\seq}}{ \IfBlankTF{#1}{\widetilde{s}^{\rm LLM}}{\widetilde{s}^{\rm LLM}_{#1}} }
\NewDocumentCommand{\done}{}{ \textsc{Completed} }
\NewDocumentCommand{\terminated}{}{ \textsc{Terminated} }

\NewDocumentCommand{\costCum}{ O{\seq} }{ t_{\problem, #1} }
\NewDocumentCommand{\timeCur}{}{ t }
\NewDocumentCommand{\cost}{}{ t' }

\NewDocumentCommand{\modExe}{O{}}{ \IfBlankTF{#1}{m^{\rm exe}}{m^{\rm exe}_{#1}} }
\NewDocumentCommand{\modLLM}{O{}}{ \IfBlankTF{#1}{m^{\rm LLM}}{m^{\rm LLM}_{#1}} }
\NewDocumentCommand{\modSetExe}{}{ \mathcal{M}^{\rm exe} }
\NewDocumentCommand{\modSetLLM}{}{ \mathcal{M}^{\rm LLM} }
\newcommand{\undoFn}{ \textsc{Undo} }
\newcommand{\searchName}{BONUS\_DFS}
\newcommand{\searchFn}{ \textsc{\searchName} }
\newcommand{\stateEmpty}{ \varnothing }
\newcommand{\fail}{ \seqEmpty }

\newcommand{\exeFn}{ \textsc{Execute} }
\newcommand{\verifyFn}{ \textsc{Verify} }

\newcommand{\StateInput}{\unskip,\;}

\NewDocumentCommand{\InputLSForLevinSearch}{O{\textbf{\emph{LS-related input:}}}}{\!
    #1
    \emph{problem} $\problem \in \problemSet$
    \StateInput \emph{number of phases} $\nPhase$
    \StateInput \emph{per-phase computation budget} $\{ \budgetTotal \}_{\phase=1}^{\nPhase}$
    \StateInput \emph{execute function} $\exeFn(\,\cdot\,)$
    \StateInput \emph{verify function} $\verifyFn(\,\cdot\,)$
\!}

\NewDocumentCommand{\InputLTS}{O{\textbf{\emph{LTS-related input:}}}}{\!
    #1
    \StateInput \emph{initial token sequence} $\seqRoot$
    \StateInput \emph{initial execution state} $\state[\seqRoot]$
    \StateInput \emph{initial LLM inference state} $\stateLLM[\seqRoot]$;
\!}

\algrenewcommand\algorithmicrequire{\textbf{Input:}}
\algrenewcommand\algorithmicensure{\textbf{Output:}}
\algnewcommand\algorithmicglobal{\textbf{Global:}}
\algnewcommand\Global{\item[\algorithmicglobal]}
\definecolor{graycomment}{gray}{0.4}
\algrenewcommand\algorithmiccomment[1]{\hfill{\small\color{graycomment}$\triangleright$~#1}}
\NewDocumentCommand{\IfInline}{m}{\State \textbf{if} #1 \textbf{then}}
\algblockdefx[Within]{Within}{EndWithin}[1]{\textbf{within time} #1 \textbf{do}}[1]{\textbf{end within}, having used time #1}
\algrenewcommand\Call[2]{\textproc{#1}\ifthenelse{\equal{#2}{}}{}{\ensuremath{\big(}#2\ensuremath{\big)}}}

\newlength{\AlgoLineLen}
\def\AlgCommentIndentMult{1}
\newif\ifAlgCommentHideNote
\pgfkeys{
  /AlgComment/.is family,
  /AlgComment,
  vspace/.store in=\AlgCommentVspace,
  color/.store in=\AlgCommentColor,
  indentmult/.store in=\AlgCommentIndentMult,
  font/.store in=\AlgCommentFont,
  hidenote/.is if=AlgCommentHideNote,
  default/.style={
    vspace=-5pt,
    color=white,
    indentmult=1,
    font=\small,
    hidenote=false
  },
}
\NewDocumentCommand{\AlgCommentBlock}{ O{} m }{%
  \pgfkeys{/AlgComment, default, #1}%
  \Statex \vspace{\AlgCommentVspace}%
  \setlength{\AlgoLineLen}{\linewidth}%
  \addtolength{\AlgoLineLen}{-\dimexpr \algorithmicindent * \AlgCommentIndentMult\relax}%
  \hspace*{\dimexpr \algorithmicindent * \AlgCommentIndentMult\relax}%
  \makebox[0pt][l]{%
    \begin{tikzpicture}[baseline, remember picture]
      \draw[line width=0.7pt] (0,0) -- (\AlgoLineLen,0);
      \ifAlgCommentHideNote\relax
      \else
        \node[
          overlay,
          anchor=north east,
          yshift=-0.2pt,
          inner sep=1pt,
          inner xsep=3pt,
          inner ysep=1pt,
          font=\AlgCommentFont,
          fill=\AlgCommentColor,
          path picture={
            \draw[line width=1.2pt]
              (path picture bounding box.south west) --
              (path picture bounding box.south east)
              (path picture bounding box.south west) --
              (path picture bounding box.north west)
              (path picture bounding box.south east) --
              (path picture bounding box.north east);
          }
        ] at (\AlgoLineLen,0)
        {$\triangleright$~#2};
      \fi
    \end{tikzpicture}%
  }%
}

\title{\vspace*{-27pt}Bias-Optimal Neural Universal Search\\ With Large Language Models}
\date{\normalsize December 2026}
\author{
    J{\"{u}}rgen Schmidhuber$^{1,2,}$\corrmark \quad
    Yanning Dai$^{1,}$\corrmark \quad
    Yifan Xu$^{1,}$\corrmark \quad
    Wenyi Wang$^{1}$ \\[0.3em]
    Firas Laakom$^{1}$ \quad
    Li Nanbo$^{1}$ \quad
    Yuhui Wang$^{1,}$\corrmark \\[0.8em]
    {
    \normalfont\small
    \begin{tabular}{@{}l@{}}
        ${}^{1}$~Center of Excellence for Generative AI, King Abdullah University of Science and Technology (KAUST)\\
        $^2$~Dalle Molle Institute for Artificial Intelligence Research (IDSIA)\\
        \corrmark~Corresponding authors\\[0.3em]
        {\footnotesize\ttfamily \{juergen.schmidhuber, yanning.dai, yifan.xu, wenyi.wang,}\\
        {\footnotesize\ttfamily \hphantom{\{}firas.laakom, nanbo.li, yuhui.wang\}@kaust.edu.sa}
    \end{tabular}
    }\vspace{.5em}
}

\maketitle

\begin{abstract}

{\em Universal Search (US)}  is an asymptotically optimal search technique for all computational problems with quickly verifiable solutions  \cite{Levin:73}. Given some problem, the {\em US}-based {\em Bias-Optimal Search} \cite{Schmidhuber:03nips} and the  {\em Optimal  Ordered Problem Solver (OOPS)} \cite{Schmidhuber:04oops} start from a probability distribution over self-delimiting (possibly nonhalting) programs that compute solution candidates.
The runtime allocated to each program test is essentially the program's probability times the total search time so far.
Previous implementations since 1994 were initialized with maximum entropy distributions over  elementary instructions of assembler-like \cite{Schmidhuber:95kol+,Schmidhuber:97nn,Schmidhuber:97bias} or FORTH-like \cite{Schmidhuber:03nips,Schmidhuber:04oops} programs.
Here we replace such low-bias, uninformative distributions by a tremendous bias towards typical human-written programs, through our novel {\em Bias-Optimal Neural Universal Search (BONUS)} for {\em Foundation Models / Large Language Models (LLMs)} that have learned to write code.
The LLM's incrementally growing, self-delimiting programs steer its  {\em chain-of-thought  (COT)} \cite{learningtothink2015} process in a series of search phases.
The first phase starts with a given program runtime limit, and the LLM receives a user-given description of a problem as an initial input.
It generates a probability distribution over tokens that are interpreted as {code in} some programming language such as Python.
A token is selected, and {the probability of the incrementally growing program is multiplied by the token's probability.}
{If the program's runtime is still within the runtime limit times its probability}, the token's action (if any) is executed, and the token (possibly with a comment) is fed back to the LLM's input in COT fashion.
This is repeated until the problem is solved, or {until} the runtime limit is reached, {or the program halts without solving the problem}, in which case we backtrack, efficiently undoing storage modifications caused by previous program prefixes \cite{Schmidhuber:04oops}, to test other yet untried  programs compatible with the runtime limit.
If none of them works, and the problem remains unsolved, we enter the next phase, double the runtime limit, and repeat.
Each phase {is allocated} roughly as much time as all previous phases taken together.
BONUS is near-bias-optimal \cite{Schmidhuber:03nips,Schmidhuber:04oops}.
If a problem of size {$k$} can be solved within {$f(k)$} time steps, BONUS will also solve it in {$O(f(k))$} time steps.
Given a {\em series} of problems, BONUS may learn to solve a new problem faster than from scratch, reducing (in OOPS style) the constant hidden in the {$O(\cdot)$} notation through exploitation of algorithmic information contained in previous problem-solving programs, which we add to the LLM's growing input sequence.
{In experiments on code generation (HumanEval, MBPP, SciCode) and puzzle solving (Game of 24, $2{\times}2{\times}2$ Rubik's Cube), BONUS outperforms standard decoding methods with the same LLM under the same token budget.
Its success rates are also competitive with those reported for tree search and agentic methods with much larger LLMs.}
From a human perspective, parts of the successful programs discovered in our experiments are highly predictable, interspersed with a few unexpected and therefore {\em interesting} {tokens}.

\vspace{0.5cm}
\noindent
{\bf Keywords:} universal search, bias-optimal problem solving, 
efficient planning \& backtracking in the space of program prefixes written by LLMs,
bias-optimal neural universal search (BONUS).

\end{abstract}

\newpage

\section{Introduction Through Previous Work}
\label{intro}

Unbeknownst to many researchers in the fields of Artificial Neural Networks (NNs) and Artificial Intelligence (AI), there are  {\em asymptotically optimal} ways of solving problems with quickly verifiable solutions  \cite{Levin:73,Hutter:01fast+,Schmidhuber:95kol+,Schmidhuber:97nn}.
An asymptotically fastest way of solving a {\em
single} given computational task is  {\em non}incremental {\em Universal Search} or  {\em Levin Search} or {\bf LS} (1970) \cite{Levin:73}
(Levin attributes similar ideas to Adleman):

Given  a universal computer, such as a universal Turing machine whose programs are bit strings, 
in the $i$-th phase $(i=1,2,3, \ldots)$ test all self-delimiting \cite{Levin:73} programs  
$\seq$ with runtime $\leq 2^i2^{-\seqLen}$ until the task is solved, where $\seqLen$ is $\seq$'s length (the number of bits in $\seq$). 
That is, short programs get much more runtime than long ones.
If some unknown $\seq$
requires at most $f(k)$ steps to solve a problem of a given class and integer size $k$, 
where $f$ is a computable function mapping integers to integers, then
LS will need at most $O(f(k))$ steps.
Its basic principles  can be explained
in one line: time-share all program tests such that each program gets a
constant fraction of the total search time. 
The 1990s saw  first implementations of these concepts for AI and NNs \cite{Schmidhuber:95kol+,Schmidhuber:97nn}.

Now let us look at  {\em incremental} optimization problems, where the $n$-th task 
$(n=1,2,3, \ldots)$
is to find an approximation to the unknown optimal solution that is better 
than the best found so far, according to some measurable performance criterion.  
Plain LS does not  profit from useful
information conveyed by earlier found solutions. 
Since $P(\seq)=2^{-\seqLen}$ can be viewed as the probability of guessing $\seq$ bit by bit by tossing an unbiased coin,
our  {\em incremental}
extension called {\em Adaptive LS} or {\bf ALS} \cite{Schmidhuber:97bias}
{\em modifies} the original probability distribution $P$ through experience with earlier tasks. 
This may greatly speed up the search \cite{Schmidhuber:97bias}.
However, 
ALS  has a prewired, heuristic, non-general, learning rate-based,
overfitting-prone, suboptimal way of changing $P$.

This became the {\em raison d'\^{e}tre} of the {\em Optimal  Ordered Problem Solver}
{\bf OOPS} \cite{Schmidhuber:04oops,Schmidhuber:03nips},
a near-{\em bias-optimal} \cite{Schmidhuber:04oops,Schmidhuber:03nips}
form of {\em curriculum learning}, that is, a
way of searching for a
program that solves each problem in an ordered  sequence
of problems,
continually organizing and managing and reusing earlier acquired knowledge.
If a new problem can be solved faster by writing a program 
that copy-edits/invokes previous code
than by solving the new problem from scratch, then OOPS will find this out. 
If not, then at least the previous solutions will not significantly slow down the search.
That is, OOPS is an {\em asymptotically optimal curriculum learner.}
To clarify, let us recall the definition of bias-optimality~\cite{Schmidhuber:03nips,Schmidhuber:04oops}:

\begin{definition} [Bias-Optimal
Searchers \cite{Schmidhuber:04oops}]
\label{bias-optimal}
{\em Let $\problemSet$ be a problem class,
$\seqSpace$ be a search space of solution candidates
(where  any problem $\problem \in \problemSet$ should have a solution in $\seqSpace$),
$\biasProb[\seq]$ be a task-dependent bias in the form of conditional probability
distributions on the candidates $\seq \in \seqSpace$. Suppose that we also have
a predefined procedure that creates and tests any given $\seq$
on any $\problem \in \problemSet$ within time $\costCum$ (typically unknown in advance).
Then} a searcher is $n$-bias-optimal ($n \geq 1$) if
for any maximal total search time $\budgetTotal[] > 0$
it is guaranteed to solve any problem $\problem \in \problemSet$
if it has a solution $\solution \in \seqSpace$
satisfying $\costCum[\solution] \leq \biasProb[\solution]~\budgetTotal[]/n$.
It is bias-optimal if  $n=1$.
\end{definition}

{The LS-based {\em Bias-Optimal Search} \cite{Schmidhuber:03nips} is near-bias-optimal: it time-shares the tests of all candidates $\seq$ such that each test gets essentially the fraction $\biasProb[\seq]$ of the total search time so far.}
OOPS can be implemented in near-bias-optimal fashion, given the initial bias \cite{Schmidhuber:04oops}.
Prefixes of tested self-delimiting \cite{Levin:74,Chaitin:75,Schmidhuber:12slimnn} 
programs are immediately executed while being generated: a prefix grows
by one instruction whenever the execution of the prefix so far requests this.
Prefixes may also recompute the probability distribution on their suffixes in arbitrary computable
ways, thus  redefining the 
probabilistic search space structure, essentially rewriting the search procedure itself.
This type of metasearching for faster search algorithms can greatly speed up the system \cite{Schmidhuber:04oops}.
For each new problem, OOPS spends half the total search time on trying to simply prolong the prefix computing the most recent
solution. This may be impossible. That's why it spends the other half on resetting the internal state and searching for a completely new solution-computing prefix. While the latter may efficiently address and invoke previously found code, its probability is defined (in the interest of bias-optimality) by the original $P$, that is, the search for it has to start from scratch, and cannot profit from earlier computations of possibly useful 
changes of $P$. 

An efficient iterative (nonrecursive)
version of OOPS  for a broad variety of initial
programming languages can be implemented in C by re-using previously published code \cite{Schmidhuber:04oops,Schmidhuber:04oopscode}.
A single global stack is used to efficiently save and restore
old contents of modified variables.
(The current computation will be interrupted through errors or halt instructions or 
 when  runtime limits 
are reached.)

\section{Generating Programs Through a Large Language Model}
\label{sec_method}

Let's now come to the main topic of this paper. To generate programs tested in bias-optimal fashion, we use an NN-based {\em Foundation Model or Large Language Model (LLM)} that was trained to write programs for traditional computers in response to prompts written in {\em natural language (NL)}.
NL is universal \cite{Goedel:31,Church:35,Turing:36} in the sense that it can describe and express traditional universal programming languages such as Python, LISP, Prolog, etc.
While the first explicit universal  formal coding language
due to G\"{o}del  (1931) \cite{Goedel:31}
was based on the integers and rather opaque to most humans, our LLM's is  much more biased towards typical human thought, and hence more practical in many applications of interest to humans. 

The LLM-generated programs steer its {\em chain-of-thought (COT)} \cite{learningtothink2015} process. Like in OOPS \cite{Schmidhuber:03nips,Schmidhuber:04oops}, programs are interpreted and executed while being incrementally generated in a way inspired by self-delimiting binary programs
\cite{Levin:74,Chaitin:75} 
studied in the theory of Kolmogorov complexity and
algorithmic probability \cite{Solomonoff:64,Kolmogorov:65,Schmidhuber:02ijfcs,Schmidhuber:02colt}.
Like in OOPS, prefixes
define the probabilities of their possible suffixes.
{Here these probabilities are computed by the LLM.
A prefix is a sequence of tokens $\seq \in \aSpace^*$ from the LLM's token set $\aSpace$.
We write $\seqRoot$ for the empty prefix, and $\seq \circ a$ for the prefix $\seq$ extended by a token $a \in \aSpace$.
Given a prefix $\seq$, the LLM outputs a probability $\biasProb[a][,\seq]$ for every possible next token $a \in \aSpace$, conditioned also on the problem $\problem \in \problemSet$, which the LLM receives as a prompt.
The probability $\biasProb[\seq]$ of a prefix $\seq$, conditioned on the problem $\problem$, is computed autoregressively:
\begin{equation}
\label{eq:prior}
\biasProb[\seqRoot] = 1, \qquad
\biasProb[\seq \circ a] = \biasProb[\seq] \, \biasProb[a][,\seq].
\end{equation}
}
Note that unlike the
traditional Turing machine-based setup
 \cite{Levin:74,Chaitin:75}
(always yielding binary programs $\seq$ with probability $2^{-\seqLen}$),
this framework of self-generated continuation probabilities
allows for token selection probabilities close to 1.0,
that is, {\em even long programs may have high probability, and thus get a lot of runtime.}

We apply bias-optimal search to LLMs as follows. There is a series of search phases {$\phase = 1, 2, \ldots$}. The first phase starts with a given runtime limit {$\budgetTotal[1]$}, and the LLM receives  a user-given description of a problem {$\problem$} as an initial input prompt (to be prolonged by the LLM's COT process during runtime).
{In each phase, we perform a depth-first search over program prefixes made of token sequences.}
{Prefixes are interpreted as {program code in} a traditional programming language (in the {code generation} experiments, our LLM will generate possibly non-halting Python code with loops and recursion).}
Note that many token sequences are {\em not} program prefixes, and this is known only at runtime: once a prefix halts, or is interrupted by an error, it is never prolonged, so no longer token sequence that starts with it is a program prefix.
Given this input{ and the current prefix $\seq$}, the LLM generates {the \emph{LLM-based bias} $\biasProb[\cdot][,\seq]$,} a probability distribution over tokens{ $a \in \aSpace$.}
{A token $a$ is selected, and if the runtime $\costCum[\seq \circ a]$ of the current prolonged program prefix $\seq \circ a$ is within the runtime limit $\budgetTotal$ times its probability $\biasProb[\seq \circ a]$, the piece of code that ends with $a$, if any (e.g., a Python statement), is \emph{executed}.}
This may take time, especially when the action involves the repeated invocation of previously defined parts of a program with loops. Eventually the token{ $a$} (possibly with an automated description of its effects in comment form) is fed back to the LLM's input in COT fashion{, which yields the LLM-based bias $\biasProb[\cdot][,\seq \circ a]$ for the next token}. {In this way, the depth-first search extends the current program token by token} until the problem is {\emph{verified} to be} solved, {or the program has terminated without solving it}, or the runtime limit is reached, in which case we backtrack efficiently like in OOPS, undoing all storage modifications caused by the current program's prefixes, to test yet untried token sequences or programs compatible with the current runtime limit. If none of them works, and the problem remains unsolved, we enter the next phase, double the runtime limit {($\budgetTotal[\phase+1] = 2\budgetTotal$)}, and repeat \cite{Schmidhuber:04oops}.

{\Cref{alg_LLM_LevinSearch} implements this search for a single problem $\problem$.
Its core operations are formalized as the following functions:
\begin{itemize}[nosep]
\item {\em Execute function.} {$\big( \state[], \modExe[\seq] \big) \gets \exeFn(\seq, \state[])$} is called for every prefix $\seq$ and executes whatever has become executable, e.g., a Python statement that ends with the last token of $\seq$.
It starts from the current {\em execution state} $\state[]$ (e.g., the variables of the Python interpreter).
It returns the new execution state {and} a record $\modExe[\seq]$ of its modifications (needed for backtracking, see below).

\item {\em LLM-based bias function.} {$\big( \stateLLM[], \modLLM[\seq], \biasProb[\cdot][,\seq] \big) \gets \budgetProbFn(\problem, \seq, \stateLLM[], \state[])$} feeds the prefix $\seq${, optionally together with} the result of its execution{,} to the LLM, reusing the current {\em LLM inference state} $\stateLLM[]$ (e.g., the key-value cache of a Transformer) where possible.
It returns the new LLM inference state, a record $\modLLM[\seq]$ of its modifications, {and} the distribution $\biasProb[\cdot][,\seq]$ over the next token.

\item {\em Termination check function.} {$\terminated(\seq, \state[])$} is true if the program $\seq$ is fully generated, which is typically signalled by a special end-of-sequence token, and its execution has ended, or if its execution has failed with an error.
Only then is $\seq$ passed to $\verifyFn$; otherwise it is extended by further tokens.

\item {\em Verify function.} {$\verifyFn(\seq, \state[])$} is true if the output of the executed program solves the problem $\problem$.
\end{itemize}}

For every prefix $\seq$, these functions are called within the {\em remaining budget} $\budgetTotal \biasProb[\seq] - \costCum$ of $\seq$ (the runtime limit times the probability of $\seq$, minus the time already spent on $\seq$).
The whole process can be interrupted at any point: as soon as this budget is used up, it stops, none of the steps that would follow is carried out, and $\seq$ is discarded for the current phase.

\begin{algorithm}[!htbp]
\caption{\ourMethodFull (\ourMethod)}
\label{alg_LLM_LevinSearch}
\small
\begin{algorithmic}[1]
\Require \emph{problem} $\problem \in \problemSet$
    \StateInput \emph{runtime limit of each phase} $\{ \budgetTotal \}_{\phase \geq 1}$
    \StateInput \emph{execute function} $\exeFn(\,\cdot\,)$
    \StateInput \emph{termination check function} $\terminated(\,\cdot\,)$
    \StateInput \emph{verify function} $\verifyFn(\,\cdot\,)$
    \StateInput \emph{LLM-based bias function} $\budgetProbFn(\,\cdot\,)$
    \StateInput \emph{token set} $\aSpace$
\Global \emph{current execution state} $\state[]$
    \StateInput \emph{current LLM inference state} $\stateLLM[]$
    \StateInput \emph{runtime} $\timeCur$ \emph{of the current prefix}

\State $\state[] \gets \stateEmpty$;\quad $\stateLLM[] \gets \stateEmpty$;\quad $\timeCur \gets 0$
    \Comment{Both states are initially empty, and no time is used}
\For{phase $\phase = 1, 2, \ldots$} \Comment{Until a verified program is returned}
    \State $\solution \gets$ \Call{\searchName}{$\problem,\, \seqRoot,\, 1,\, \budgetGlobal$}
        \Comment{Search of phase $\phase$ from the empty prefix, of probability $1$}
    \IfInline{$\solution \neq \fail$}{ \Return $\solution$}
        \Comment{Otherwise: next phase}
\EndFor
\Statex
\Function{\searchName}{$\problem,\, \seq,\, \biasProb[\seq],\, \budgetGlobal$}
    \Comment{Returns a solution with prefix $\seq$, or $\fail$ if none}
    \AlgCommentBlock[indentmult=1]{Execute and verify prefix}
    \vspace{1.1em}
    \State $\modExe[\seq] \gets \varnothing$;\quad $\modLLM[\seq] \gets \varnothing$;\quad
        $\biasProb[\cdot][,\seq] \gets \varnothing$
    \Within{$\budgetGlobal \biasProb[\seq] - \timeCur$}
        \Comment{$\timeCur$: runtime of the current prefix $\seq$; interrupted when the time is used up}
        \State $\big( \state[],\, \modExe[\seq] \big) \gets \exeFn\big( \seq,\, \state[] \big)$
            \Comment{$\modExe[\seq]$ records the modifications of $\state[]$}
        \If{$\terminated(\seq,\, \state[])$}
            \IfInline{$\verifyFn\big( \seq,\, \state[] \big)$}{ \Return $\seq$}
                \Comment{A terminated program: return it if verified}
        \Else
            \Comment{Not yet terminated: $\modLLM[\seq]$ records the modifications of $\stateLLM[]$}
            \State $\big( \stateLLM[],\, \modLLM[\seq],\, \biasProb[\cdot][,\seq] \big) \gets
                \budgetProbFn\big( \problem,\, \seq,\, \stateLLM[],\, \state[] \big)$
        \EndIf
    \EndWithin{$\cost$}
    \State $\timeCur \gets \timeCur + \cost$

    \AlgCommentBlock[indentmult=1]{Expand prefix}
    \vspace{0.9em}
    \If{$\biasProb[\cdot][,\seq] \neq \varnothing$}
        \Comment{Otherwise $\seq$ has terminated, or the block was interrupted}
        \ForAll{token $a \in \aSpace$}
            \State $\biasProb[\seq \circ a] \gets \biasProb[\seq] \, \biasProb[a][,\seq]$
                \Comment{Bias of the child, \Cref{eq:prior}}
            \If{$\budgetGlobal \biasProb[\seq \circ a ] - \timeCur > 0$}
                \Comment{Only a child with positive budget is tried}
                \State $\solution \gets$ \Call{\searchName}{$\problem,\, \seq \circ a,\, \biasProb[\seq \circ a],\, \budgetGlobal$}
                \IfInline{$\solution \neq \fail$}{ \Return $\solution$}
                    \Comment{A solution is passed on at once}
            \EndIf
        \EndFor
    \EndIf

    \AlgCommentBlock[indentmult=1]{Backtrack\vphantom{p}}%
    \vspace{0.9em}
    \State $\stateLLM[] \gets \undoFn\big(\stateLLM[],\, \modLLM[\seq]\big)$;\quad
        $\state[] \gets \undoFn\big(\state[],\, \modExe[\seq]\big)$
        \Comment{Both states are again as before the block}
    \State $\timeCur \gets \timeCur - \cost$
        \Comment{$\cost$ of this call: $\timeCur$ is again the runtime of the parent prefix}
    \State \Return $\fail$
        \Comment{$\seq$ is discarded}
    \AlgCommentBlock[indentmult=0, hidenote=true, vspace=-0.8em]{}
\EndFunction
\end{algorithmic}
\end{algorithm}

Note that the time required for {both generating programs with the LLM and testing them} is fully taken into account.
{The runtime $\costCum$ of a prefix $\seq$ is accumulated call by call: the time $\cost$ used by {the calls} of $\exeFn${, $\verifyFn$,} and $\budgetProbFn$ for $\seq$ or for a shorter prefix of $\seq$ is added to $\costCum$.
For a terminated program $\seq$, this is the time $\costCum$ of \Cref{bias-optimal} to create and test it.}
In \Cref{alg_LLM_LevinSearch}, a global variable $\timeCur$ holds the runtime $\costCum$ of the prefix $\seq$ currently being tested: the time $\cost$ spent on $\seq$ is added to $\timeCur$ and subtracted again on backtracking.

Note also that we must efficiently trace all storage modifications caused by programs that modify external devices, such that they can be undone during backtracking in a way that essentially does not cost more time than the forward computation itself. The OOPS paper \cite{Schmidhuber:04oops} provides a detailed description of efficient backtracking.
As in OOPS, we maintain a single global execution state $\state[]$, the state after executing the current prefix $\seq$.
In addition, there is now a single global LLM inference state $\stateLLM[]$, maintained in the same way.
Every call of $\exeFn$ or $\budgetProbFn$ changes its state and returns a modification record, $\modExe[\seq]$ or $\modLLM[\seq]$, which lists the changed variables together with their original values.
On backtracking, an undo function $\undoFn$ writes the original values back and deletes the variables that the call created, restoring the state to what it was before the call.
As in OOPS \cite{Schmidhuber:04oops,Schmidhuber:04oopscode}, the search can also be implemented efficiently without recursion.

Each phase {is allocated} roughly as much time as all previous phases taken together, {i.e., $\budgetTotal = \sum_{j=1}^{\phase-1} \budgetTotal[j] + {\rm const}$ (holds because $\budgetTotal[\phase+1] = 2\budgetTotal$), and no phase uses more than its allocated time}. That is, all the previous phases don't cost more than the {time allocated to the} final phase in which the solution is found.
The runtime allocated to each program prefix{ $\seq$} is essentially its probability{ $\biasProb[\seq]$} times the total {time allocated} so far.
This preserves the asymptotic optimality of LS and OOPS: if a problem of size {$k$} can be solved within {$f(k)$} time steps, our Bias-Optimal Neural Universal Search (BONUS) will also solve it in {$O(f(k))$} time steps.

Given a series of problems, BONUS may learn to solve a new problem faster than from scratch, possibly greatly reducing the constant hidden in the $O(\cdot)$ notation, through exploitation of algorithmic information contained in previous problem-solving programs \cite{Schmidhuber:04oops}, which we add to the LLM's growing input sequence. However, in the interest of bias-optimality, just to make sure that the previous problem solutions don't introduce a bias {\em against} solving the new problem faster, {one could} also spend half the total search time (like in OOPS) on trying to solve the new problem from scratch, without keeping previous problem-solving programs in memory. {Such an easy-to-implement variant would preserve} the asymptotic optimality of BONUS as well as its near-bias-optimality with respect to its {\em initial} bias.

The fascinating thing about using LLMs as programmable computers is that they are pre-trained to know a lot about solving problems that humans find interesting, and their self-generated probability distributions over self-delimiting programs reflect this enormous pre-wired bias. Problems that are easy or trivial from the given LLM's perspective will be quickly solved through high-probability extensions of the original problem-defining prompt. More interesting are problems whose solution requires some backtracking and the time-consuming discovery of some {\em surprising}  low-probability extension. {See \Cref{app:examples} for examples.}

Of course, the same techniques are applicable to Foundation Models that are not LLMs but vision or video or physical action models etc. Here the prompts may include images and other real vector-valued data.

Recent work has started to connect LLMs to Levin-style search.
\citet{achille2026agents} show in theory that a prior learned from data, such as that of an LLM, speeds up Universal Search \cite{Levin:73,Solomonoff:64} by the information the data share with the solution, but do not turn this into a practical search method.
\citet{pendurkar2025policy} use the LLM's token probabilities to guide the search of Tree-of-Thoughts \cite{yao2023tot}.
However, they build on Levin Tree Search \cite{orseau2018single} rather than on Universal Search itself, and differ from BONUS in three ways:
(i) Levin Tree Search limits the number of expanded search nodes, not the runtime, so the time for executing and testing a candidate is not taken into account.
In particular, {\em a single candidate that does not halt would block the whole search forever}, whereas BONUS interrupts every candidate as soon as its share of the runtime is used up;
(ii) Levin Tree Search is a best-first search: among all unexpanded nodes, it always expands the node $\seq$ with the highest priority $\biasProb[\seq]/\seqLen$, its probability divided by its depth. It therefore has to store many partial paths simultaneously, causing a memory explosion, whereas BONUS efficiently maintains only the state of the current prefix;
(iii) \citeauthor{pendurkar2025policy}'s search \cite{pendurkar2025policy} is restricted to a few thoughts sampled from the LLM at each step, whereas BONUS searches directly the space of token sequences.

\section{Experiments}
\label{sec_experiments}

We evaluate \ourMethod on several benchmarks of different types and report the \emph{success rate}, i.e., the fraction of problems solved.
In \emph{code generation} (\Cref{sec_exp_code}), the task is to write a program that meets the requirements of a given programming problem; a candidate program is accepted if it passes the unit tests of the problem.
In \emph{puzzle solving} (\Cref{sec_exp_puzzles}), the task is to solve an instance of a puzzle, the Game of 24 or the $2{\times}2{\times}2$ Rubik's Cube, where a solution is a short sequence of discrete steps, arithmetic operations or cube moves. Such puzzles have a fixed set of rules under which a candidate can be checked exactly, every step depends on the steps before it, and one wrong step anywhere invalidates the whole sequence, so a likely-looking answer is rarely correct.

\paragraph{Implementation of \ourMethod.}
The depth-first search of \Cref{alg_LLM_LevinSearch} is implemented without recursion, with an explicit stack.
Budgets and costs are measured in wall-clock seconds of LLM queries and execution.
{The runtime limit of the first phase is $\budgetTotal[1] = 60$ seconds and is doubled in every additional phase ($\budgetTotal[\phase+1] = 2\budgetTotal$). The search for a solution to a problem is stopped after a total of 24 hours.}
The functions $\exeFn$, $\terminated$, and $\verifyFn$ depend on the task, and their instantiations are described in \Cref{sec_exp_code,sec_exp_puzzles}.

\paragraph{Compared methods.}
We compare against several decoding baselines. \emph{Greedy Decoding} decodes a single output greedily. \emph{Sampling~(Single)} draws a single sample; \emph{Sampling~(Multiple)} draws multiple samples and counts a problem as solved if any sample passes the verification. Unless otherwise stated, both use a temperature of $0.7$. \emph{Beam Search} runs beam search and counts a problem as solved if any beam passes.
For a fair comparison, Sampling~(Multiple) and Beam Search use, on each problem, the same number of tokens as \ourMethod consumed on it (this number determines how many samples are drawn and the beam width).
We call the number of tokens a method consumes its \emph{token cost}, where every expansion of \ourMethod counts as one token.
For reference, we also list results of other methods from the literature (\emph{reference methods}), including prompting, tree and graph search, iterative refinement, agentic frameworks, and task-specific training.
These results follow the settings of the respective papers, which may differ from ours in the LLM, the token cost, the test set, and the use of verification.

\paragraph{LLMs.}
On all benchmarks but SciCode, we use Qwen3~\cite{qwen3} at four sizes (4B, 8B, 14B, and 32B parameters) in non-thinking mode.
On SciCode, we use Qwen3.8-27B~\cite{qwen38,qwen38next} at thinking effort \emph{low}; \ourMethod does not search over the thinking tokens, which are generated once per sub-problem, but only over the answer that follows them.
Sampling on SciCode uses a temperature of $0.6$, the setting of the Artificial Analysis leaderboard~\cite{aa_scicode}, from which we take the results of the frontier LLMs in \Cref{tab:verifier-scicode}.
On every benchmark, \ourMethod and the decoding baselines use the same LLM, the same prompt, and the same verification, so that they differ only in how the output is generated.

\subsection{Code Generation}
\label{sec_exp_code}

\paragraph{Benchmarks.}
We use three code generation benchmarks.
\emph{HumanEval}~\cite{chen2021codex} consists of 164 hand-written problems, each given as a function signature with a docstring; the task is to complete the function, and the tests that come with the problem, which are not shown in the prompt, serve as the unit tests.
\emph{MBPP}~\cite{austin2021mbpp} consists of basic problems meant to be solvable by entry-level programmers, each given as a short natural-language description with three \texttt{assert} statements, which also serve as the unit tests; the task is to write the full function, and we use the 500 problems of the test split.
\emph{SciCode}~\cite{tian2024scicode} consists of research-level problems from the natural sciences, written by domain scientists; each problem is a sequence of sub-problems to be solved in order, each of which asks for one function or class that may use the code of the earlier sub-problems.
We use the test split, 65 problems with 288 sub-problems.
For a later sub-problem, the code found for the earlier ones is added to the prompt and loaded into the interpreter; if no verified code was found for a sub-problem, the first candidate that passed the syntax check is used instead.
A solution to a sub-problem is verified by the test cases of the benchmark, and the success rate is the fraction of sub-problems solved.

\paragraph{Instantiation of the functions.}
A program is Python code, which is run incrementally while it is being generated, in the spirit of OOPS.
The functions of \Cref{alg_LLM_LevinSearch} that depend on the task are implemented as follows.
\begin{itemize}[nosep]
  \item \emph{Execute function.} $\exeFn$ is called for every token, but for most tokens there is nothing to run: the Python interpreter actually executes code only when a statement is complete.
  \begin{itemize}[nosep]
    \item \emph{When code is actually executed.} A simple statement (an assignment, a call, a \texttt{return}) is executed at the end of its line; a compound statement with an indented body (a loop, an \texttt{if}, a nested \texttt{def}) only once the whole block is complete, i.e., when the next statement at the enclosing indentation level appears or the program ends. Every completed line is syntax-checked at once.
    \item \emph{Execution under all test cases.} A statement is executed once for every test case of the problem: the arguments of the case are bound to the parameters of the generated function, the function body runs in an interpreter state of its own, and a returned value is checked against the assertion of the case at once.
    \item \emph{Execution state.} $\state[]$ consists of the interpreter states of all test cases; on SciCode, the verified code of the previous sub-problems is loaded into them in advance.
  \end{itemize}

  \item \emph{Termination check function.} {$\terminated(\seq, \state[])$} is true in two cases. (i)~The last token is the end-of-sequence token and all statements of the program have been executed to the end. (ii)~A completed line is a syntax error, raises a runtime error on some test case, or returns a value that violates the assertion of some test case; a single failing case suffices.

  \item \emph{Verify function.} {$\verifyFn(\seq, \state[])$} is true if, on every test case, the generated function has returned a value that satisfies the assertion of the case, which is never so in case~(ii). It reads these results from $\state[]$, where $\exeFn$ has recorded them.
\end{itemize}
An execution that uses up the remaining budget, e.g., in an infinite loop, is interrupted, and the prefix is discarded for the current phase.

\begin{figure}[!t]
\centering
\includegraphics[width=\linewidth]{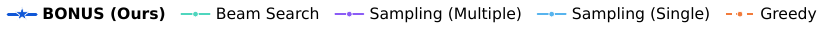}\\[3pt]
\begin{subfigure}[b]{0.344\linewidth}
\centering
\includegraphics[width=\linewidth]{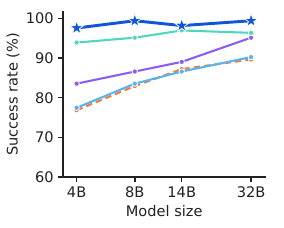}
\caption{HumanEval}
\label{fig:code-scaling-he}
\end{subfigure}\hspace{0.04\linewidth}
\begin{subfigure}[b]{0.344\linewidth}
\centering
\includegraphics[width=\linewidth]{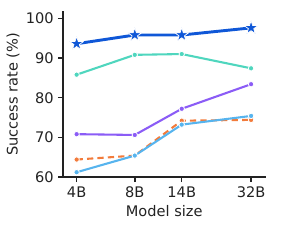}
\caption{MBPP}
\label{fig:code-scaling-mbpp}
\end{subfigure}

\caption{\textbf{Code generation performance across model sizes on HumanEval and MBPP.} The model-size axis is logarithmic.}
\label{fig:code-scaling}
\end{figure}

\paragraph{Overall Performance.}
\Cref{tab:verifier-coding,tab:verifier-scicode} report the success rates on HumanEval, MBPP, and SciCode.
On HumanEval and MBPP, \ourMethod consistently outperforms all decoding baselines across model sizes, achieving success rates of up to $99.4\%$ and $97.6\%$, respectively.
As shown in \Cref{fig:code-scaling}, although the decoding baselines generally benefit from larger LLMs, \ourMethod with Qwen3-4B outperforms every decoding baseline at every model size, including Qwen3-32B, a model eight times larger.
This highlights the effectiveness of search in compensating for the limited capacity of a small LLM.
On SciCode, \ourMethod achieves a success rate of $59.0\%$, exceeding the strongest decoding baseline by $14.6$ percentage points.
These success rates also compare favorably with those reported for reference methods that use substantially larger LLMs, including methods based on GPT-4o on HumanEval and MBPP, and the single-sample results of GPT-6 Astra, Gemini 3.8 Flash, and Qwen3.8-2.4T-A95B from the Artificial Analysis leaderboard~\cite{aa_scicode} on SciCode.

\begin{table}[htbp]
\centering
\small
\setlength{\abovecaptionskip}{6pt}
\setlength{\belowcaptionskip}{4pt}
\caption{
\textbf{Success rates (\%) on HumanEval and MBPP.}
The first block reports the results of \ourMethod and the decoding baselines with Qwen3-4B/8B/14B/32B; the other blocks list reference methods from the literature.
\textbf{Bold} indicates the best result among our runs in each column.
}
\label{tab:verifier-coding}
\renewcommand{\arraystretch}{1.15}
\setlength{\tabcolsep}{3.5pt}
\setlength{\aboverulesep}{0pt}
\setlength{\belowrulesep}{0pt}
\begin{tabular}{l l cccc c cccc}
\toprule
\multirow{2}{*}{\textbf{Method}} & \multirow{2}{*}{\textbf{Model}} & \multicolumn{4}{c}{\textbf{HumanEval}} & & \multicolumn{4}{c}{\textbf{MBPP}} \\
\cmidrule(lr){3-6}\cmidrule(l){8-11}
 & & 4B & 8B & 14B & 32B & & 4B & 8B & 14B & 32B \\
\midrule
Greedy Decoding     & \multirow{5}{*}{Qwen3} & $76.8$ & $82.9$ & $87.2$ & $89.6$ & & $64.4$ & $65.4$ & $74.2$ & $74.4$ \\
Sampling (Single)   & & $77.4$ & $83.5$ & $86.6$ & $90.2$ & & $61.2$ & $65.4$ & $73.2$ & $75.4$ \\
Sampling (Multiple) & & $83.5$ & $86.6$ & $89.0$ & $95.1$ & & $70.8$ & $70.6$ & $77.2$ & $83.4$ \\
Beam Search         & & $93.9$ & $95.1$ & $97.0$ & $96.3$ & & $85.8$ & $90.8$ & $91.0$ & $87.4$ \\
\rowcolor{oursblue!8}
\textbf{\ourMethod (Ours)} & & $\mathbf{97.6}$ & $\mathbf{99.4}$ & $\mathbf{98.2}$ & $\mathbf{99.4}$ & & $\mathbf{93.6}$ & $\mathbf{95.8}$ & $\mathbf{95.8}$ & $\mathbf{97.6}$ \\
\midrule
\multicolumn{11}{l}{\textit{Tree search}} \\
ReMCTS~\cite{wang2026remcts}          & Qwen3               & --       & $93.9$ & $82.9$ & $95.1$ & & --     & $74.2$ & $65.6$ & $78.0$ \\
LATS~\cite{zhou2024lats}              & GPT-4               & \multicolumn{4}{c}{$92.7$} & & \multicolumn{4}{c}{--}     \\
\midrule
\multicolumn{11}{l}{\textit{Iterative refinement}} \\
Reflexion~\cite{shinn2023reflexion}   & Qwen3               & --       & $86.6$ & --     & $93.3$ & & --     & $82.0$ & --     & $86.9$ \\
Reflexion~\cite{shinn2023reflexion}   & GPT-4               & \multicolumn{4}{c}{$91.0$} & & \multicolumn{4}{c}{$77.1$} \\
LDB~\cite{zhong2024ldb}               & GPT-3.5             & \multicolumn{4}{c}{$82.9$} & & \multicolumn{4}{c}{$76.0$} \\
\midrule
\multicolumn{11}{l}{\textit{Agentic frameworks}} \\
AgentCoder~\cite{huang2023agentcoder} & GPT-4               & \multicolumn{4}{c}{$96.3$} & & \multicolumn{4}{c}{$91.8$} \\
MapCoder~\cite{islam2024mapcoder}     & GPT-4               & \multicolumn{4}{c}{$93.9$} & & \multicolumn{4}{c}{$83.1$} \\
AFlow~\cite{zhang2025aflow}           & GPT-4o-mini         & \multicolumn{4}{c}{$94.7$} & & \multicolumn{4}{c}{$83.4$} \\
CodeSim~\cite{islam2025codesim}       & GPT-4o              & \multicolumn{4}{c}{$95.1$} & & \multicolumn{4}{c}{$90.7$} \\
\bottomrule
\end{tabular}
\end{table}

\begin{table}[htbp]
\centering
\small
\setlength{\abovecaptionskip}{6pt}
\setlength{\belowcaptionskip}{4pt}
\caption{
\textbf{Success rates (\%) on SciCode.}
The first block reports the results of \ourMethod and the decoding baselines with Qwen3.8-27B; the other blocks list reference methods from the literature.
The results of the frontier LLMs are the scores on the Artificial Analysis leaderboard~\cite{aa_scicode}; the thinking effort of an LLM, where the leaderboard specifies one, is given in parentheses after its name.
}
\label{tab:verifier-scicode}
\renewcommand{\arraystretch}{1.15}
\setlength{\tabcolsep}{8pt}
\setlength{\aboverulesep}{0pt}
\setlength{\belowrulesep}{0pt}
\begin{tabular}{l l c}
\toprule
\textbf{Method} & \textbf{Model} & \textbf{Success rate (\%)} \\
\midrule
Greedy Decoding     & \multirow{5}{*}{Qwen3.8-27B} & $38.5$ \\
Sampling (Single)   & & $42.4$ \\
Sampling (Multiple) & & $44.4$ \\
Beam Search         & & $42.4$ \\
\rowcolor{oursblue!8}
\textbf{\ourMethod (Ours)} & & $\mathbf{59.0}$ \\
\midrule
\multicolumn{3}{l}{\textit{Prompting}} \\
Sampling (Single) & GPT-6 Astra (max)       & $56.5$ \\
Sampling (Single) & Gemini 3.8 Flash (high) & $56.6$ \\
Sampling (Single) & Qwen3.8-2.4T-A95B       & $54.1$ \\
\midrule
\multicolumn{3}{l}{\textit{Agentic frameworks}} \\
LATS~\cite{zhou2024lats}                    & GPT-4o           & $17.3$ \\
Generator--Critic~\cite{wang2025scicodemas} & DeepSeek-V3      & $32.6$ \\
MOSAIC~\cite{raghavan2025mosaic}            & GPT-4o           & $39.9$ \\
MOSAIC~\cite{raghavan2025mosaic}            & Gemini 2.5 Flash & $41.3$ \\
MOSAIC~\cite{raghavan2025mosaic}            & Claude Sonnet 4  & $41.7$ \\
\bottomrule
\end{tabular}
\end{table}

\begin{figure}[!t]
\centering
\includegraphics[width=\linewidth]{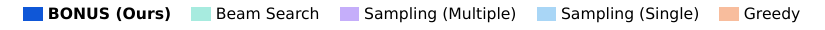}\\[3pt]
\begin{subfigure}[b]{0.495\linewidth}
\centering
\includegraphics[width=\linewidth]{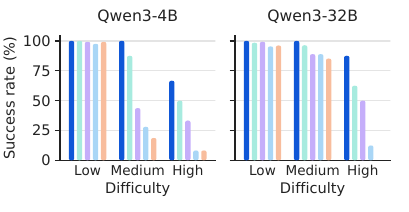}
\caption{HumanEval}
\label{fig:code-difficulty-he}
\end{subfigure}\hfill
\begin{subfigure}[b]{0.495\linewidth}
\centering
\includegraphics[width=\linewidth]{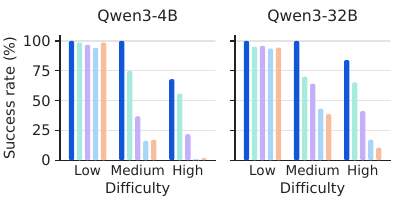}
\caption{MBPP}
\label{fig:code-difficulty-mbpp}
\end{subfigure}
\caption{\textbf{Success rates by problem difficulty on HumanEval and MBPP with Qwen3-4B/32B.} 
Problems are grouped by the number of non-top-1 tokens in the solution found by \ours{}: low (0), medium (1), and high ($\geq$2, or unsolved).
This grouping reflects the difficulty of a problem for the LLM used, not its intrinsic difficulty.
Group sizes (low/medium/high) are 120/32/12 and 129/27/8 for HumanEval, and 308/92/100 and 358/67/75 for MBPP, with Qwen3-4B/32B, respectively.}
\label{fig:code-difficulty}
\end{figure}

\paragraph{Performance under Different Problem Difficulties.}
To see when and why \ours{} improves over the baselines, we group the problems by difficulty, defined by the number of non-top-1 tokens in the solution found by \ours{}, i.e., of tokens other than the most probable next token of the LLM (\Cref{fig:code-difficulty}; see \Cref{app:per-size} for Qwen3-8B/14B).
While all methods achieve comparable success rates on low-difficulty problems, their performance differs substantially on problems for which \ours{} discovers solutions containing non-top-1 tokens.
This highlights the advantage of \ours{} in exploring alternatives to the LLM's most probable continuations.

\begin{figure}[!t]
\centering
\includegraphics[width=\linewidth]{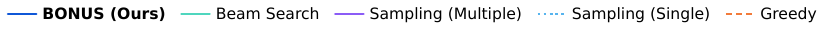}\\[3pt]
\begin{subfigure}[b]{0.495\linewidth}
\centering
\includegraphics[width=\linewidth]{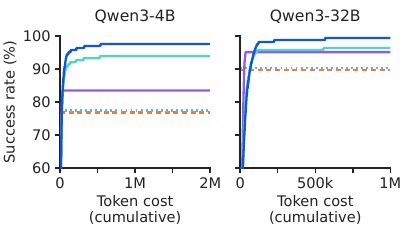}
\caption{HumanEval}
\label{fig:code-curves-he}
\end{subfigure}\hfill
\begin{subfigure}[b]{0.495\linewidth}
\centering
\includegraphics[width=\linewidth]{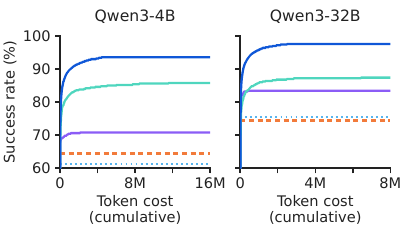}
\caption{MBPP}
\label{fig:code-curves-mbpp}
\end{subfigure}
\caption{\textbf{Success rates versus cumulative token cost on HumanEval and MBPP with Qwen3-4B/32B.} For each method, problems are sorted by increasing token cost. The horizontal axis shows the cumulative token cost, and the vertical axis shows the cumulative fraction of benchmark problems solved. Unsolved problems contribute to the cost but not to the success rate. \Cref{fig:app-curves-mid} shows the corresponding results for Qwen3-8B/14B.}
\label{fig:code-curves}
\end{figure}

\paragraph{Performance versus Token Cost.}
\Cref{fig:code-curves} shows the success rates of \ours{} and the baselines against cumulative token cost for Qwen3-4B/32B (see \Cref{app:per-size} for Qwen3-8B/14B).
At comparable token costs, \ours{} generally achieves higher success rates than the decoding baselines, indicating that its performance gains do not come at the expense of token efficiency.
Moreover, a stronger LLM provides a better bias for the search, reducing the token cost of finding solutions.
With each of the three larger LLMs, \ours{} achieves a higher success rate than with Qwen3-4B at roughly half the total token cost or less.

\paragraph{Ablation on Solution Reuse.}
We also test whether exploiting previous solutions allows \ours{} to solve a new problem faster than from scratch (\Cref{sec_method}).
We use SciCode, where each problem is a series of sub-problems solved in order, with the solutions to earlier sub-problems added to the LLM's input and the execution namespace.
These solutions thus have two effects: later programs can call the functions they define, and, as part of the prompt, they change the LLM's probability distribution over later programs.
As shown in \Cref{tab:app-iso}, solving from scratch, i.e., without exploiting previous solutions, reduces the success rate from 59.0\% to 45.5\% and increases the mean token cost per sub-problem by 17.6\%.

\begin{table}[!t]
\centering
\small
\caption{\textbf{Ablation of solution reuse in \ours{} on SciCode.} The token cost of a sub-problem is the number of tokens \ours{} consumes until it finds a solution or reaches the time limit (\Cref{sec_experiments}).}
\label{tab:app-iso}
\setlength{\tabcolsep}{8pt}
\begin{tabular}{lcc}
\toprule
Variant & Success rate (\%) & Mean {token cost} per sub-problem \\
\midrule
\ours{} with solution reuse & 59.0 & 38,691 \\
\ours{} w/o solution reuse (from scratch) & 45.5 & 45,504 \\
\bottomrule
\end{tabular}
\end{table}

\FloatBarrier

\subsection{Puzzle Solving}
\label{sec_exp_puzzles}

\paragraph{Benchmarks.}
In the \emph{Game of 24}~\cite{yao2023tot}, four numbers are given and the task is to form an arithmetic expression that uses each of them exactly once, together with $+$, $-$, $\times$, and $/$, and evaluates to~$24$. Following prior work~\cite{yao2023tot,parashar2025sys2bench}, we use the 100 puzzles with indices 901--1000 of the standard list, which is sorted by human solving time.
The prompt contains five solved examples, and the answer is a single line with the expression.
In the \emph{$2{\times}2{\times}2$ Rubik's Cube} task, each instance is a scrambled cube, given as the colors of its 24 stickers face by face, whose optimal solution has between one and four moves (2, 51, 40, and 7 of the 100 instances, respectively). A solution is a sequence of moves from the set $\{$\texttt{U}, \texttt{U'}, \texttt{U2}, \texttt{R}, \texttt{R'}, \texttt{R2}, \texttt{F}, \texttt{F'}, \texttt{F2}$\}$ in standard face-turn notation: \texttt{U}, \texttt{R}, and \texttt{F} turn the up, right, and front face clockwise by $90^\circ$, a prime denotes the counterclockwise quarter turn, and \texttt{2} the half turn.

\paragraph{Instantiation of the functions.}
On both puzzles a program is a single answer line, so the functions of \Cref{alg_LLM_LevinSearch} are much simpler than for code generation.
\begin{itemize}[nosep]
  \item \emph{Execute function.} Executing a token has no side effects, so $\exeFn$ only detects the end of the answer.

  \item \emph{Termination check function.} {$\terminated(\seq, \state[])$} holds once the answer has ended, i.e., at the end of the line or at the end-of-sequence token.

  \item \emph{Verify function.} {$\verifyFn$ checks the finished answer against the rules of the puzzle: for the Game of 24, that the expression uses exactly the four given numbers and evaluates to~$24$; for the cube, that applying the moves to the given scrambled state in a cube simulator solves it with at most eleven moves. This check takes negligible time.}
\end{itemize}

\begin{figure}[!t]
\centering
\includegraphics[width=\linewidth]{figs/legend_scaling.pdf}\\[3pt]
\begin{subfigure}[b]{0.344\linewidth}
\centering
\includegraphics[width=\linewidth]{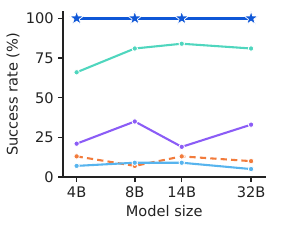}
\caption{Game of 24}
\label{fig:puzzle-scaling-g24}
\end{subfigure}\hspace{0.04\linewidth}
\begin{subfigure}[b]{0.344\linewidth}
\centering
\includegraphics[width=\linewidth]{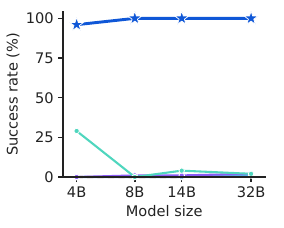}
\caption{Rubik's Cube}
\label{fig:puzzle-scaling-cube}
\end{subfigure}
\caption{\textbf{Puzzle-solving performance across model sizes on Game of 24 and Rubik's Cube.} The model-size axis is logarithmic.}
\label{fig:puzzle-scaling}
\end{figure}

\paragraph{Overall Performance.}
\Cref{tab:verifier-planning} reports the success rates on both puzzles.
\ourMethod consistently outperforms all decoding baselines, achieving success rates of $100\%$ on Game of 24 and $96$--$100\%$ on Rubik's Cube.
As shown in \Cref{fig:puzzle-scaling}, unlike on the code-generation benchmarks, increasing model size brings limited improvements to the decoding baselines, and \ourMethod with Qwen3-4B outperforms every decoding baseline at every model size.
The success rates of \ourMethod are also on par with or above those reported for the reference methods, including those employing substantially larger LLMs, tree and graph search, agentic frameworks, and task-specific training.
On Rubik's Cube, correct solutions often require moves to which the underlying LLM assigns low probability, which makes them hard to find for methods that favor high-probability continuations.
In contrast, \ourMethod systematically backtracks to explore less probable alternatives.
These results highlight the effectiveness of \ourMethod even on tasks that the underlying LLMs struggle to solve directly.

\begin{table}[htbp]
\centering
\small
\setlength{\abovecaptionskip}{6pt}
\setlength{\belowcaptionskip}{4pt}
\caption{
\textbf{Success rates (\%) on 2$\times$2$\times$2 Rubik's Cube and Game of 24.}
The first block reports the results of \ourMethod and the decoding baselines with Qwen3-4B/8B/14B/32B; the other blocks list reference methods from the literature.
\textbf{Bold} indicates the best result among our runs in each column.
}
\label{tab:verifier-planning}
\renewcommand{\arraystretch}{1.15}
\setlength{\tabcolsep}{3.5pt}
\setlength{\aboverulesep}{0pt}
\setlength{\belowrulesep}{0pt}
\begin{tabular}{l l cccc c cccc}
\toprule
\multirow{2}{*}{\textbf{Method}} & \multirow{2}{*}{\textbf{Model}} & \multicolumn{4}{c}{\textbf{2$\times$2$\times$2 Rubik's Cube}} & & \multicolumn{4}{c}{\textbf{Game of 24}} \\
\cmidrule(lr){3-6}\cmidrule(l){8-11}
 & & 4B & 8B & 14B & 32B & & 4B & 8B & 14B & 32B \\
\midrule
Greedy Decoding     & \multirow{5}{*}{Qwen3} & $0.0$  & $0.0$ & $0.0$ & $1.0$ & & $13.0$ & $7.0$  & $13.0$ & $10.0$ \\
Sampling (Single)   & & $0.0$  & $0.0$ & $0.0$ & $1.0$ & & $7.0$  & $9.0$  & $9.0$  & $5.0$  \\
Sampling (Multiple) & & $0.0$  & $1.0$ & $1.0$ & $2.0$ & & $21.0$ & $35.0$ & $19.0$ & $33.0$ \\
Beam Search         & & $29.0$ & $0.0$ & $4.0$ & $2.0$ & & $66.0$ & $81.0$ & $84.0$ & $81.0$ \\
\rowcolor{oursblue!8}
\textbf{\ourMethod (Ours)} & & $\mathbf{96.0}$ & $\mathbf{100.0}$ & $\mathbf{100.0}$ & $\mathbf{100.0}$ & & $\mathbf{100.0}$ & $\mathbf{100.0}$ & $\mathbf{100.0}$ & $\mathbf{100.0}$ \\
\midrule
\multicolumn{11}{l}{\textit{Prompting}} \\
CoT (best of 100)~\cite{yao2023tot} & GPT-4 & \multicolumn{4}{c}{--}     & & \multicolumn{4}{c}{$49.0$}  \\
AoT~\cite{sel2024aot}             & GPT-4   & \multicolumn{4}{c}{--}     & & \multicolumn{4}{c}{$71.0$}  \\
BoT~\cite{yang2024bot}            & GPT-4   & \multicolumn{4}{c}{--}     & & \multicolumn{4}{c}{$82.4$}  \\
IO prompting~\cite{parashar2025sys2bench} & OpenAI o1-mini & \multicolumn{4}{c}{$0.0$} & & \multicolumn{4}{c}{$77.0$} \\
IO prompting~\cite{parashar2025sys2bench} & OpenAI o1      & \multicolumn{4}{c}{$0.6$} & & \multicolumn{4}{c}{$73.0$} \\
\midrule
\multicolumn{11}{l}{\textit{Tree and graph search}} \\
ToT~\cite{yao2023tot}             & Llama-3.1-8B        & \multicolumn{4}{c}{$0.6$}  & & \multicolumn{4}{c}{$1.0$}  \\
ToT~\cite{yao2023tot}             & Llama-3.1-70B       & \multicolumn{4}{c}{$0.6$}  & & \multicolumn{4}{c}{$59.0$} \\
ToT~\cite{yao2023tot}             & GPT-4   & \multicolumn{4}{c}{$19.6$} & & \multicolumn{4}{c}{$74.0$}  \\
RAP~\cite{hao2023rap}             & Llama-3.1-8B        & \multicolumn{4}{c}{$0.6$}  & & \multicolumn{4}{c}{$1.0$}  \\
LATS~\cite{zhou2024lats}          & GPT-3.5 & \multicolumn{4}{c}{--}     & & \multicolumn{4}{c}{$44.0$}  \\
GoT~\cite{besta2024got}           & GPT-4   & \multicolumn{4}{c}{$18.0$} & & \multicolumn{4}{c}{$63.0$}  \\
ToS~\cite{katz2024tos}            & GPT-4   & \multicolumn{4}{c}{--}     & & \multicolumn{4}{c}{$100.0$} \\
FoT~\cite{bi2025fot}              & Llama-3-8B-Instruct & \multicolumn{4}{c}{--}     & & \multicolumn{4}{c}{$78.0$} \\
CaT~\cite{azarmehr2026cat}        & GPT-4   & \multicolumn{4}{c}{--}     & & \multicolumn{4}{c}{$81.0$}  \\
\midrule
\multicolumn{11}{l}{\textit{Agentic frameworks}} \\
CR~\cite{zhang2025cr}             & GPT-4   & \multicolumn{4}{c}{--}     & & \multicolumn{4}{c}{$98.0$}  \\
FoA~\cite{klein2025foa}           & GPT-4   & \multicolumn{4}{c}{--}     & & \multicolumn{4}{c}{$76.0$}  \\
\midrule
\multicolumn{11}{l}{\textit{Task-specific training}} \\
FoR~\cite{yu2025for}              & Llama-3-8B          & \multicolumn{4}{c}{$10.9$} & & \multicolumn{4}{c}{$48.0$} \\
XoT~\cite{ding2024xot}            & GPT-4   & \multicolumn{4}{c}{$83.6$} & & \multicolumn{4}{c}{$85.4$}  \\
\bottomrule
\end{tabular}
\end{table}

\begin{figure}[!t]
\centering
\includegraphics[width=\linewidth]{figs/legend_bars.pdf}\\[3pt]
\begin{subfigure}[b]{0.495\linewidth}
\centering
\includegraphics[width=\linewidth]{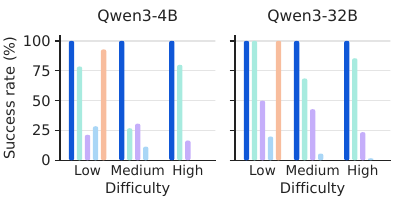}
\caption{Game of 24}
\label{fig:puzzle-difficulty-g24}
\end{subfigure}\hfill
\begin{subfigure}[b]{0.495\linewidth}
\centering
\includegraphics[width=\linewidth]{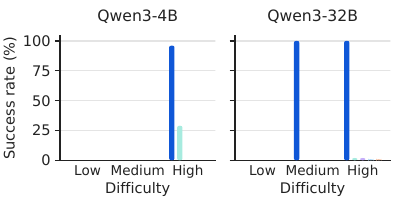}
\caption{Rubik's Cube}
\label{fig:puzzle-difficulty-cube}
\end{subfigure}
\caption{\textbf{Success rates by problem difficulty on Game of 24 and Rubik's Cube with Qwen3-4B/32B.} Problems are grouped as in \Cref{fig:code-difficulty}.
Group sizes (low/medium/high) are 14/26/60 and 10/35/55 for Game of 24, and 0/0/100 and 0/2/98 for Rubik's Cube, with Qwen3-4B/32B, respectively. Groups containing no problems are left blank.}
\label{fig:puzzle-difficulty}
\end{figure}

\paragraph{Performance under Different Problem Difficulties.}
\Cref{fig:puzzle-difficulty} compares success rates across the difficulty levels defined in \Cref{sec_exp_code} (see \Cref{app:per-size} for Qwen3-8B/14B).
Compared with the code-generation benchmarks, a larger proportion of puzzles falls into the high-difficulty group, particularly on Rubik's Cube.
Nevertheless, \ours{} maintains high success rates and a substantial advantage over the baselines.

\begin{figure}[!t]
\centering
\includegraphics[width=\linewidth]{figs/legend_curves.pdf}\\[3pt]
\begin{subfigure}[b]{0.495\linewidth}
\centering
\includegraphics[width=\linewidth]{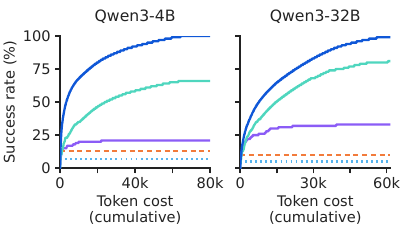}
\caption{Game of 24}
\label{fig:puzzle-curves-g24}
\end{subfigure}\hfill
\begin{subfigure}[b]{0.495\linewidth}
\centering
\includegraphics[width=\linewidth]{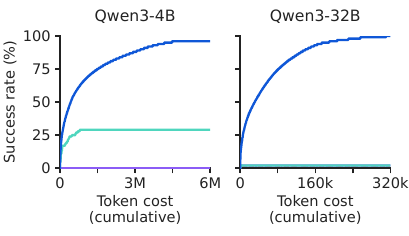}
\caption{Rubik's Cube}
\label{fig:puzzle-curves-cube}
\end{subfigure}
\caption{\textbf{Success rates versus cumulative token cost on Game of 24 and Rubik's Cube with Qwen3-4B/32B.} The curves are constructed as in \Cref{fig:code-curves}. \Cref{fig:app-curves-mid} shows the corresponding results for Qwen3-8B/14B.}
\label{fig:puzzle-curves}
\end{figure}

\paragraph{Performance versus Token Cost.}
On both puzzles, \ours{} achieves substantially higher success rates than the baselines at comparable cumulative token costs (\Cref{fig:puzzle-curves} and \Cref{app:per-size}).
The advantage is particularly pronounced on Rubik's Cube, where using more tokens brings little improvement to the decoding baselines.
These results indicate that the performance gains of \ours{} arise not simply from additional computation, but from a more effective use of the tokens consumed.

\FloatBarrier

\section{Conclusion}
\label{sec_conclusion}

Unbeknownst to many contemporary AI researchers, theoretical computer science (TCS) has produced asymptotically optimal search techniques for very broad classes of problems, originally formulated in the context of the elementary universal formal constructs and computers studied in TCS since 1931 \cite{Goedel:31,Church:35,Turing:36}.
Potentially huge, computer-dependent, constant slow-downs hidden in the $O(\cdot)$ notation of TCS have scared practitioners away from implementing such techniques (exceptions confirm the rule \cite{Schmidhuber:95kol+,Schmidhuber:97nn,Schmidhuber:97bias,Schmidhuber:03nips,Schmidhuber:04oops}).
To overcome this impediment, we use modern LLMs as much more complex universal computers that are pre-trained on lots of programs and other data collected from the WWW to exhibit a tremendous probabilistic bias towards typical human-designed programs.
Our {\em Bias-Optimal Neural Universal Search (BONUS)} exploits this bias in near-bias-optimal fashion, avoiding huge constant slow-downs for many problems that humans consider interesting.
We get universality, asymptotic optimality, and practical feasibility all at the same time!

\bibliography{js,exp}

@article{chen2021codex,
  title   = {Evaluating Large Language Models Trained on Code},
  author  = {Chen, Mark and Tworek, Jerry and Jun, Heewoo and Yuan, Qiming and Pinto, Henrique Ponde de Oliveira and Kaplan, Jared and Edwards, Harri and Burda, Yuri and Joseph, Nicholas and Brockman, Greg and others},
  journal = {arXiv preprint arXiv:2107.03374},
  year    = {2021}
}

@article{austin2021mbpp,
  title   = {Program Synthesis with Large Language Models},
  author  = {Austin, Jacob and Odena, Augustus and Nye, Maxwell and Bosma, Maarten and Michalewski, Henryk and Dohan, David and Jiang, Ellen and Cai, Carrie and Terry, Michael and Le, Quoc and Sutton, Charles},
  journal = {arXiv preprint arXiv:2108.07732},
  year    = {2021}
}

@inproceedings{tian2024scicode,
  title     = {{SciCode}: A Research Coding Benchmark Curated by Scientists},
  author    = {Tian, Minyang and Gao, Luyu and Zhang, Shizhuo Dylan and Chen, Xinan and Fan, Cunwei and Guo, Xuefei and Haas, Roland and Ji, Pan and Krongchon, Kittithat and Li, Yao and others},
  booktitle = {Advances in Neural Information Processing Systems (NeurIPS), Datasets and Benchmarks Track},
  volume    = {37},
  pages     = {30624--30650},
  year      = {2024}
}

@inproceedings{yao2023tot,
  title     = {Tree of Thoughts: Deliberate Problem Solving with Large Language Models},
  author    = {Yao, Shunyu and Yu, Dian and Zhao, Jeffrey and Shafran, Izhak and Griffiths, Thomas L. and Cao, Yuan and Narasimhan, Karthik},
  booktitle = {Advances in Neural Information Processing Systems (NeurIPS)},
  volume    = {36},
  pages     = {11809--11822},
  year      = {2023}
}

@article{qwen3,
  title   = {{Qwen3} Technical Report},
  author  = {Yang, An and Li, Anfeng and Yang, Baosong and Zhang, Beichen and Hui, Binyuan and Zheng, Bo and Yu, Bowen and Gao, Chang and Huang, Chengen and Lv, Chenxu and others},
  journal = {arXiv preprint arXiv:2505.09388},
  year    = {2025}
}

@misc{qwen38,
  title  = {{Qwen3.8-Max}: A New Bar for Coding and Cowork},
  author = {{Qwen Team}},
  howpublished = {\url{https://qwen.ai/blog?id=qwen3.8}},
  month  = {August},
  year   = {2026}
}

@article{qwen38next,
  title   = {On the Design of {Qwen3.8-Next} Architecture: Evaluation, Efficiency, and Training Stability},
  author  = {Qiu, Zihan and Wang, Zekun and Li, Xiao and Li, Yanpeng and Xu, Yang and Wang, Yixuan and Zhang, Huaqing and Men, Rui and Mao, Bochao and Zhang, Chengruidong and others},
  journal = {arXiv preprint arXiv:2608.30320},
  year    = {2026}
}

@misc{aa_scicode,
  title        = {{SciCode} Benchmark Leaderboard},
  author       = {{Artificial Analysis}},
  howpublished = {\url{https://artificialanalysis.ai/evaluations/scicode}},
  note         = {Accessed 2026-10-19},
  year         = {2026}
}

@article{parashar2025sys2bench,
  title   = {Inference-Time Computations for {LLM} Reasoning and Planning: A Benchmark and Insights},
  author  = {Parashar, Shubham and Olson, Blake and Khurana, Sambhav and Li, Eric and Ling, Hongyi and Caverlee, James and Ji, Shuiwang},
  journal = {arXiv preprint arXiv:2502.12521},
  year    = {2025}
}

@inproceedings{shinn2023reflexion,
  title     = {Reflexion: Language Agents with Verbal Reinforcement Learning},
  author    = {Shinn, Noah and Cassano, Federico and Gopinath, Ashwin and Narasimhan, Karthik and Yao, Shunyu},
  booktitle = {Advances in Neural Information Processing Systems (NeurIPS)},
  volume    = {36},
  pages     = {8634--8652},
  year      = {2023}
}

@inproceedings{zhou2024lats,
  title     = {Language Agent Tree Search Unifies Reasoning, Acting, and Planning in Language Models},
  author    = {Zhou, Andy and Yan, Kai and Shlapentokh-Rothman, Michal and Wang, Haohan and Wang, Yu-Xiong},
  booktitle = {Proceedings of the 41st International Conference on Machine Learning (ICML)},
  series    = {PMLR},
  volume    = {235},
  pages     = {62138--62160},
  year      = {2024}
}

@inproceedings{islam2024mapcoder,
  title     = {{MapCoder}: Multi-Agent Code Generation for Competitive Problem Solving},
  author    = {Islam, Md. Ashraful and Ali, Mohammed Eunus and Parvez, Md Rizwan},
  booktitle = {Proceedings of the 62nd Annual Meeting of the Association for Computational Linguistics (Volume 1: Long Papers)},
  pages     = {4912--4944},
  year      = {2024}
}

@article{huang2023agentcoder,
  title     = {{AgentCoder}: Multi-Agent-based Code Generation with Iterative Testing and Optimisation},
  author    = {Huang, Dong and Zhang, Jie M. and Luck, Michael and Bu, Qingwen and Qing, Yuhao and Cui, Heming},
  journal   = {arXiv preprint arXiv:2312.13010},
  year      = {2023}
}

@inproceedings{zhong2024ldb,
  title     = {Debug like a Human: A Large Language Model Debugger via Verifying Runtime Execution Step by Step},
  author    = {Zhong, Li and Wang, Zilong and Shang, Jingbo},
  booktitle = {Findings of the Association for Computational Linguistics: ACL 2024},
  pages     = {851--870},
  year      = {2024}
}

@inproceedings{zhang2025aflow,
  title     = {{AFlow}: Automating Agentic Workflow Generation},
  author    = {Zhang, Jiayi and Xiang, Jinyu and Yu, Zhaoyang and Teng, Fengwei and Chen, XiongHui and Chen, Jiaqi and Zhuge, Mingchen and Cheng, Xin and Hong, Sirui and Wang, Jinlin and Zheng, Bingnan and Liu, Bang and Luo, Yuyu and Wu, Chenglin},
  booktitle = {International Conference on Learning Representations (ICLR)},
  year      = {2025}
}

@inproceedings{islam2025codesim,
  title     = {{CodeSim}: Multi-Agent Code Generation and Problem Solving through Simulation-Driven Planning and Debugging},
  author    = {Islam, Md. Ashraful and Ali, Mohammed Eunus and Parvez, Md Rizwan},
  booktitle = {Findings of the Association for Computational Linguistics: NAACL 2025},
  pages     = {5128--5154},
  year      = {2025}
}

@article{wang2026remcts,
  title     = {{ReMCTS}: Reflection-Enhanced {Monte Carlo} Tree Search for Code Generation},
  author    = {Wang, Huifei and Huang, Xinying and Sun, Yiheng and Yuan, Yifan},
  journal   = {arXiv preprint arXiv:2609.34717},
  year      = {2026}
}

@article{raghavan2025mosaic,
  title     = {{MOSAIC}: Multi-agent Orchestration for Task-Intelligent Scientific Coding},
  author    = {Raghavan, Siddeshwar and Mallick, Tanwi},
  journal   = {arXiv preprint arXiv:2510.08804},
  year      = {2025}
}

@inproceedings{wang2025scicodemas,
  title     = {Scalability of {LLM}-Based Multi-Agent Systems for Scientific Code Generation: A Preliminary Study},
  author    = {Wang, Yuru and Zhang, Kaiyan and Tian, Kai and Zeng, Sihang and Lv, Xingtai and Ding, Ning and Qi, Biqing and Zhou, Bowen},
  booktitle = {Proceedings of The 3rd Workshop on Mathematical Natural Language Processing (MathNLP 2025)},
  pages     = {50--61},
  year      = {2025}
}

@inproceedings{hao2023rap,
  title     = {Reasoning with Language Model is Planning with World Model},
  author    = {Hao, Shibo and Gu, Yi and Ma, Haodi and Hong, Joshua and Wang, Zhen and Wang, Daisy and Hu, Zhiting},
  booktitle = {Proceedings of the 2023 Conference on Empirical Methods in Natural Language Processing},
  pages     = {8154--8173},
  year      = {2023}
}

@inproceedings{besta2024got,
  title     = {Graph of Thoughts: Solving Elaborate Problems with Large Language Models},
  author    = {Besta, Maciej and Blach, Nils and Kubicek, Ales and Gerstenberger, Robert and Podstawski, Michal and Gianinazzi, Lukas and Gajda, Joanna and Lehmann, Tomasz and Niewiadomski, Hubert and Nyczyk, Piotr and Hoefler, Torsten},
  booktitle = {Proceedings of the AAAI Conference on Artificial Intelligence},
  volume    = {38},
  pages     = {17682--17690},
  year      = {2024}
}

@inproceedings{sel2024aot,
  title     = {Algorithm of Thoughts: Enhancing Exploration of Ideas in Large Language Models},
  author    = {Sel, Bilgehan and Tawaha, Ahmad and Khattar, Vanshaj and Jia, Ruoxi and Jin, Ming},
  booktitle = {Proceedings of the 41st International Conference on Machine Learning (ICML)},
  series    = {PMLR},
  volume    = {235},
  pages     = {44136--44189},
  year      = {2024}
}

@inproceedings{ding2024xot,
  title     = {Everything of Thoughts: Defying the Law of {P}enrose Triangle for Thought Generation},
  author    = {Ding, Ruomeng and Zhang, Chaoyun and Wang, Lu and Xu, Yong and Ma, Minghua and Zhang, Wei and Qin, Si and Rajmohan, Saravan and Lin, Qingwei and Zhang, Dongmei},
  booktitle = {Findings of the Association for Computational Linguistics: ACL 2024},
  pages     = {1638--1662},
  year      = {2024}
}

@inproceedings{yang2024bot,
  title     = {Buffer of Thoughts: Thought-Augmented Reasoning with Large Language Models},
  author    = {Yang, Ling and Yu, Zhaochen and Zhang, Tianjun and Cao, Shiyi and Xu, Minkai and Zhang, Wentao and Gonzalez, Joseph E. and Cui, Bin},
  booktitle = {Advances in Neural Information Processing Systems (NeurIPS)},
  volume    = {37},
  year      = {2024}
}

@article{zhang2025cr,
  title     = {Cumulative Reasoning with Large Language Models},
  author    = {Zhang, Yifan and Yang, Jingqin and Yuan, Yang and Yao, Andrew Chi-Chih},
  journal   = {Transactions on Machine Learning Research (TMLR)},
  year      = {2025}
}

@inproceedings{klein2025foa,
  title     = {Fleet of Agents: Coordinated Problem Solving with Large Language Models},
  author    = {Klein, Lars Henning and Potamitis, Nearchos and Aydin, Roland and West, Robert and Gulcehre, Caglar and Arora, Akhil},
  booktitle = {Proceedings of the 42nd International Conference on Machine Learning (ICML)},
  series    = {PMLR},
  volume    = {267},
  pages     = {30986--31019},
  year      = {2025}
}

@inproceedings{bi2025fot,
  title     = {Forest-of-Thought: Scaling Test-Time Compute for Enhancing {LLM} Reasoning},
  author    = {Bi, Zhenni and Han, Kai and Liu, Chuanjian and Tang, Yehui and Wang, Yunhe},
  booktitle = {Proceedings of the 42nd International Conference on Machine Learning (ICML)},
  series    = {PMLR},
  volume    = {267},
  pages     = {4253--4267},
  year      = {2025}
}

@inproceedings{yu2025for,
  title     = {Flow of Reasoning: Training {LLMs} for Divergent Reasoning with Minimal Examples},
  author    = {Yu, Fangxu and Jiang, Lai and Kang, Haoqiang and Hao, Shibo and Qin, Lianhui},
  booktitle = {Proceedings of the 42nd International Conference on Machine Learning (ICML)},
  series    = {PMLR},
  volume    = {267},
  pages     = {73115--73145},
  year      = {2025}
}

@article{azarmehr2026cat,
  title     = {Caterpillar of Thoughts: The Optimal Test-Time Algorithm for Large Language Models},
  author    = {Azarmehr, Amir and Behnezhad, Soheil and Ghafari, Alma},
  journal   = {arXiv preprint arXiv:2603.22784},
  year      = {2026}
}

@inproceedings{katz2024tos,
  title     = {Thought of Search: Planning with Language Models Through The Lens of Efficiency},
  author    = {Katz, Michael and Kokel, Harsha and Srinivas, Kavitha and Sohrabi, Shirin},
  booktitle = {Advances in Neural Information Processing Systems (NeurIPS)},
  volume    = {37},
  pages     = {138491--138568},
  year      = {2024}
}

@article{achille2026agents,
  title   = {{AI} Agents as Universal Task Solvers},
  author  = {Achille, Alessandro and Soatto, Stefano},
  journal = {Entropy},
  volume  = {28},
  number  = {3},
  pages   = {332},
  year    = {2026}
}

@article{pendurkar2025policy,
  title   = {Policy-Guided Search on {Tree-of-Thoughts} for Efficient Problem Solving with Bounded Language Model Queries},
  author  = {Pendurkar, Sumedh and Sharon, Guni},
  journal = {Transactions on Machine Learning Research (TMLR)},
  year    = {2025}
}

@inproceedings{orseau2018single,
  title     = {Single-Agent Policy Tree Search With Guarantees},
  author    = {Orseau, Laurent and Lelis, Levi H. S. and Lattimore, Tor and Weber, Th{\'e}ophane},
  booktitle = {Advances in Neural Information Processing Systems (NeurIPS)},
  volume    = {31},
  year      = {2018}
}

@article{Schmidhuber:04oops,
    title         = {Optimal Ordered Problem Solver},
    author        = {J. Schmidhuber},
    year          = 2004,
    journal       = {Machine Learning},
    volume        = 54,
    pages         = {211--254},
}

@misc{Schmidhuber:04oopscode,
    title         = {http://www.idsia.ch/\~{ }juergen/oopscode.c --- Source Code of the asymptotically optimal curriculum learner {OOPS} \cite{Schmidhuber:04oops} in crystalline format},
    author        = {J. Schmidhuber},
    year          = 2004,
}

@article{learningtothink2015,
    title         = {On learning to think: Algorithmic information theory for novel combinations of reinforcement learning controllers and recurrent neural world models},
    author        = {J. Schmidhuber},
    year          = 2015,
    journal       = {arXiv preprint arXiv:1511.09249},
}

@inproceedings{Schmidhuber:03nips,
    title         = {Bias-Optimal Incremental Problem Solving},
    author        = {J. Schmidhuber},
    year          = 2003,
    booktitle     = {Advances in Neural Information Processing Systems 15 (NIPS 15)},
    publisher     = {MIT Press},
    address       = {Cambridge, MA},
    pages         = {1571--1578},
    editor        = {S. Becker and S. Thrun and K. Obermayer},
}

@techreport{Schmidhuber:12slimnn,
    title         = {Self-Delimiting Neural Networks},
    author        = {J. Schmidhuber},
    year          = 2012,
    number        = {IDSIA-08-12, arXiv:1210.0118v1 [cs.NE]},
    institution   = {The Swiss AI Lab IDSIA},
}

@incollection{Schmidhuber:02colt,
    title         = {The {Speed Prior:} A New Simplicity Measure Yielding Near-Optimal Computable Predictions},
    author        = {J. Schmidhuber},
    year          = 2002,
    booktitle     = {Proceedings of the 15th Annual Conference on Computational Learning Theory (COLT 2002)},
    publisher     = {Springer},
    address       = {Sydney, Australia},
    series        = {Lecture Notes in Artificial Intelligence},
    pages         = {216--228},
    editor        = {J. Kivinen and R. H. Sloan},
}

@article{Schmidhuber:02ijfcs,
    title         = {Hierarchies of generalized {Kolmogorov} complexities and nonenumerable universal measures computable in the limit},
    author        = {J. Schmidhuber},
    year          = 2002,
    journal       = {International Journal of Foundations of Computer Science},
    volume        = 13,
    number        = 4,
    pages         = {587--612},
}

@article{Goedel:31,
    title         = {\"{U}ber formal unentscheidbare {S\"{a}tze der Principia Mathematica und verwandter Systeme I}},
    author        = {K. G\"{o}del},
    year          = 1931,
    journal       = {Monatshefte f\"{u}r Mathematik und Physik},
    volume        = 38,
    pages         = {173--198},
}

@article{Church:35,
    title         = {An unsolvable problem of elementary number theory},
    author        = {A. Church},
    year          = 1935,
    journal       = {Bulletin of the American Mathematical Society},
    volume        = 41,
    pages         = {332--333},
}

@article{Turing:36,
    title         = {On Computable Numbers, with an Application to the {Entscheidungsproblem}},
    author        = {A. M. Turing},
    year          = 1936,
    journal       = {Proceedings of the London Mathematical Society, Series 2},
    volume        = 41,
    pages         = {230--267},
}

@article{Hutter:01fast+,
    title         = {The Fastest and Shortest Algorithm for All Well-Defined Problems},
    author        = {M. Hutter},
    year          = 2002,
    journal       = {International Journal of Foundations of Computer Science},
    publisher     = {World Scientific},
    volume        = 13,
    number        = 3,
    pages         = {431--443},
    url           = {http://arxiv.org/abs/cs.CC/0102018},
    note          = {(On J. Schmidhuber's SNF grant 20-61847)},
    ftp           = {ftp://ftp.idsia.ch/pub/techrep/IDSIA-16-00.ps.gz},
}

@article{Chaitin:75,
    title         = {A theory of program size formally identical to information theory},
    author        = {Chaitin, G. J.},
    year          = 1975,
    journal       = {Journal of the ACM},
    volume        = 22,
    number        = 3,
    pages         = {329--340},
}

@article{Kolmogorov:65,
    title         = {Three approaches to the quantitative definition of information},
    author        = {A. N. Kolmogorov},
    year          = 1965,
    journal       = {Problems of Information Transmission},
    volume        = 1,
    pages         = {1--11},
}

@article{Levin:73,
    title         = {Universal sequential search problems},
    author        = {L. A. Levin},
    year          = 1973,
    journal       = {Problems of Information Transmission},
    volume        = 9,
    number        = 3,
    pages         = {265--266},
}

@article{Levin:74,
    title         = {Laws of information (nongrowth) and aspects of the foundation of probability theory},
    author        = {L. A. Levin},
    year          = 1974,
    journal       = {Problems of Information Transmission},
    volume        = 10,
    number        = 3,
    pages         = {206--210},
}

@inproceedings{Schmidhuber:95kol+,
    title         = {Discovering Solutions with  Low {Kolmogorov} Complexity and High Generalization Capability},
    author        = {J. Schmidhuber},
    year          = 1995,
    booktitle     = {Machine Learning: Proceedings of the Twelfth International Conference},
    publisher     = {Morgan Kaufmann Publishers, San Francisco, CA},
    pages         = {488--496},
    editor        = {A. Prieditis and S. Russell},
    notes         = {Based on TR FKI-194-94, TUM, 1994},
}

@article{Schmidhuber:97nn,
    title         = {Discovering Neural Nets with Low {Kolmogorov} Complexity and High Generalization Capability},
    author        = {J. Schmidhuber},
    year          = 1997,
    journal       = {Neural Networks},
    volume        = 10,
    number        = 5,
    pages         = {857--873},
}

@article{Schmidhuber:97bias,
    title         = {Shifting inductive bias with success-story algorithm, adaptive {Levin} search, and incremental self-improvement},
    author        = {J. Schmidhuber and J. Zhao and M. Wiering},
    year          = 1997,
    journal       = {Machine Learning},
    volume        = 28,
    pages         = {105--130},
}

@article{Solomonoff:64,
    title         = {A formal theory of inductive inference. {Part I}},
    author        = {R. J. Solomonoff},
    year          = 1964,
    journal       = {Information and Control},
    volume        = 7,
    pages         = {1--22},
}
\bibliographystyle{plainnat}

\clearpage
\appendix
\crefalias{section}{appendix}\crefalias{subsection}{subappendix}

\FloatBarrier
\section{Additional Results}
\label{app:per-size}
\begin{figure}[!htbp]
\centering
\includegraphics[width=\linewidth]{figs/legend_curves.pdf}\\[3pt]
\begin{subfigure}[b]{0.495\linewidth}
\centering
\includegraphics[width=\linewidth]{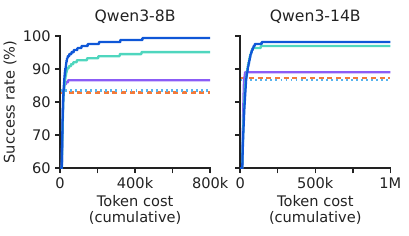}
\caption{HumanEval}
\label{fig:app-curves-mid-he}
\end{subfigure}\hfill
\begin{subfigure}[b]{0.495\linewidth}
\centering
\includegraphics[width=\linewidth]{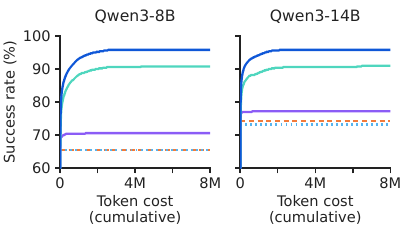}
\caption{MBPP}
\label{fig:app-curves-mid-mbpp}
\end{subfigure}
\\[6pt]
\begin{subfigure}[b]{0.495\linewidth}
\centering
\includegraphics[width=\linewidth]{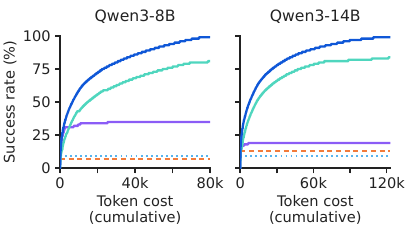}
\caption{Game of 24}
\label{fig:app-curves-mid-g24}
\end{subfigure}\hfill
\begin{subfigure}[b]{0.495\linewidth}
\centering
\includegraphics[width=\linewidth]{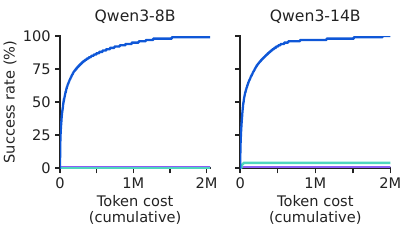}
\caption{Rubik's Cube}
\label{fig:app-curves-mid-cube}
\end{subfigure}
\caption{\textbf{Success rates versus cumulative token cost with Qwen3-8B/14B.} The curves are constructed as in \Cref{fig:code-curves}.}
\label{fig:app-curves-mid}
\end{figure}

\begin{figure}[!htbp]
\centering
\includegraphics[width=\linewidth]{figs/legend_bars.pdf}\\[3pt]
\begin{subfigure}[b]{0.495\linewidth}
\centering
\includegraphics[width=\linewidth]{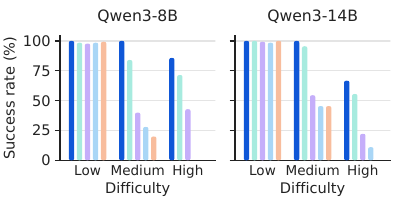}
\caption{HumanEval}
\label{fig:app-difficulty-mid-he}
\end{subfigure}\hfill
\begin{subfigure}[b]{0.495\linewidth}
\centering
\includegraphics[width=\linewidth]{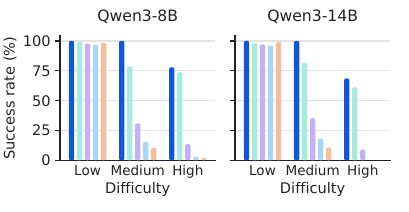}
\caption{MBPP}
\label{fig:app-difficulty-mid-mbpp}
\end{subfigure}
\\[6pt]
\begin{subfigure}[b]{0.495\linewidth}
\centering
\includegraphics[width=\linewidth]{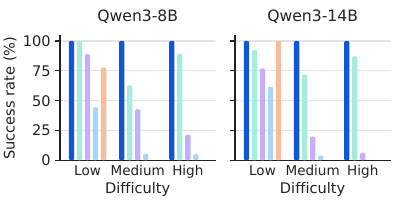}
\caption{Game of 24}
\label{fig:app-difficulty-mid-g24}
\end{subfigure}\hfill
\begin{subfigure}[b]{0.495\linewidth}
\centering
\includegraphics[width=\linewidth]{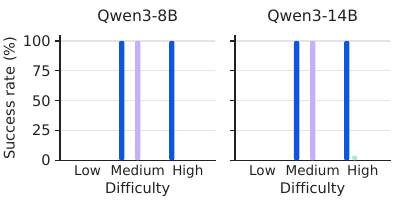}
\caption{Rubik's Cube}
\label{fig:app-difficulty-mid-cube}
\end{subfigure}
\caption{\textbf{Success rates by problem difficulty with Qwen3-8B/14B.} Problems are grouped as in \Cref{fig:code-difficulty}. Group sizes (low/medium/high) are 132/25/7 and 133/22/9 for HumanEval, 321/84/95 and 368/65/67 for MBPP, and 9/35/56 and 13/25/62 for Game of 24, with Qwen3-8B/14B, respectively. For Rubik's Cube, the group sizes are 0/1/99 for both models. Groups containing no problems are left blank.}
\label{fig:app-difficulty-mid}
\end{figure}

\Cref{fig:app-curves-mid,fig:app-difficulty-mid} present additional results for Qwen3-8B/14B on token cost and problem difficulty, respectively, complementing the results in \Cref{sec_exp_code,sec_exp_puzzles}.
Across all four benchmarks, \ours{} generally achieves higher success rates than the baselines at comparable cumulative token costs.
\ours{} also consistently outperforms Beam Search and Sampling (Multiple) in the high-difficulty groups, showing that its advantages over conventional decoding methods extend across all four model sizes.

\FloatBarrier
\raggedbottom
\section{Example Prompts and Solutions}
This section presents example prompts used in our experiments (\Cref{app:prompts}) and the corresponding solutions found by \ours{} (\Cref{app:examples}) for each benchmark.

\subsection{Prompts}
\label{app:prompts}
In each prompt below, the part that is specific to the problem or sub-problem is shown in blue; the rest is the same for all instances of the benchmark.

\newpage
\paragraph{HumanEval.}
We show the prompt for problem 77, which asks whether a given integer is the cube of some integer (solutions in \Cref{fig:app-tok-humaneval_77}).

\begin{userbox}{HumanEval Prompt}
Complete the function below. Output the full function including the 'def' line, no explanation.

@def iscube(a):
    '''
    Write a function that takes an integer a and returns True
    if this ingeger is a cube of some integer number.
    Note: you may assume the input is always valid.
    Examples:
    iscube(1) ==> True
    iscube(2) ==> False
    iscube(-1) ==> True
    iscube(64) ==> True
    iscube(0) ==> True
    iscube(180) ==> False
    '''@
\end{userbox}

\paragraph{MBPP.}
We show the prompt for problem 182, with its three \texttt{assert} statements (solutions in \Cref{fig:app-tok-mbpp_182}).

\begin{userbox}{MBPP Prompt}
@Write a function to find uppercase, lowercase, special character and numeric values using regex.@
Your code should satisfy the following assertion:
@assert find_character("ThisIsGeeksforGeeks") == (['T', 'I', 'G', 'G'], ['h', 'i', 's', 's', 'e', 'e', 'k', 's', 'f', 'o', 'r', 'e', 'e', 'k', 's'], [], [])@
@assert find_character("Hithere2") == (['H'], ['i', 't', 'h', 'e', 'r', 'e'], ['2'], [])@
@assert find_character("HeyFolks32") == (['H', 'F'], ['e', 'y', 'o', 'l', 'k', 's'], ['3', '2'], [])@
Output the full function including the 'def' line, no explanation.
\end{userbox}

\paragraph{Game of 24.}
We show the five-shot prompt of Yao et al.~\cite{yao2023tot} for the numbers 1, 9, 10, and 13 (solutions in \Cref{fig:app-tok-game24_65}). It is given to the LLM as plain text, whereas the prompts of the other benchmarks use the chat template of the LLM.

\begin{userbox}{Game of 24 Prompt}
Use numbers and basic arithmetic operations (+ - * /) to obtain 24.
Input: 4 4 6 8
Answer: (4 + 8) * (6 - 4) = 24
Input: 2 9 10 12
Answer: 2 * 12 * (10 - 9) = 24
Input: 4 9 10 13
Answer: (13 - 9) * (10 - 4) = 24
Input: 1 4 8 8
Answer: (8 / 4 + 1) * 8 = 24
Input: 5 5 5 9
Answer: 5 + 5 + 5 + 9 = 24
Input: @1 9 10 13@
\end{userbox}

\newpage
\paragraph{Rubik's Cube.}
We show the prompt for instance 59, which gives the sticker colors of each face of the scrambled cube, the allowed moves, and the conditions for a valid solution (solutions in \Cref{fig:app-tok-cube_59pair}).

\begin{userbox}{2$\times$2$\times$2 Rubik's Cube Prompt}
Give your output in the format: The answer is <moves>. Now follow the following instructions: 
You are a virtual expert in solving a 2x2 Pocket Cube. Your task is to restore a scrambled 2x2 Rubik's Cube to its original state. All the given problems can be solved in 1 to 4 moves. You cannot exceed more than 11 moves. Provide the sequence of moves required for the restoration. Please follow the instructions and rules below to complete the solving:
1. A 2x2 Pocket Cube has six faces, namely: [Upper, Front, Bottom, Left, Right, Back] Each consisting of a 2x2 grid of squares, with each square having its own color.
2. Colors in the Cube are represented in numbers: [0, 1, 2, 3, 4, 5]
3. You must make move to the Cube to achieve a Restored State. Note that we just need each face to have same numbers, no matter which face has which color.
4. A restoration of a Pocket Cube is to move squares in each face to have same numbers.
5. You are only allowed to use following moves [U, U', U2, R, R', R2, F, F', F2].

Now strictly follow the above process to form Restoration Moves.
[STATEMENT]
As initial state of the cube, facing each face head on, I have that
[Initial Cube State]:
@Top:
3 3
3 3

Right:
1 1
2 2

Front:
5 5
1 1

Bottom:
0 0
0 0

Left:
4 4
5 5

Back:
2 2
4 4@
\end{userbox}

\newpage
\paragraph{SciCode.}
We show the prompt for sub-problem 77.3 (the minimum image vector between two atoms in a molecular dynamics simulation). It contains the programs that \ours{} found for the two earlier sub-problems, \texttt{wrap} (77.1) and \texttt{dist} (77.2); the solution is shown in \Cref{fig:app-tok-scicode_77}.

\begin{userbox}{SciCode Prompt}
You are solving a multi-step scientific computing problem. The overall problem:
@Write a Script to integrate the Berendsen thermalstat and barostat into molecular dynamics calculation through velocity Verlet algorithm. The particles are placed in a periodic cubic system, interacting with each other through truncated and shifted Lenard-Jones potential and force.The Berendsen thermalstat and barostat adjust the velocities and positions of particles in our simulation to control the system's temperature and pressure, respectively. The implementation should enable switching the thermostat and barostat on or off with a condition on their respective time constants.@

The following functions from previous steps are already implemented and available in the namespace (do not repeat them):
@import math
import numpy as np
import scipy as sp
from scipy.constants import  Avogadro

def wrap(r, L):
    '''Apply periodic boundary conditions to a vector of coordinates r for a cubic box of size L.
    Parameters:
    r : The (x, y, z) coordinates of a particle.
    L (float): The length of each side of the cubic box.
    Returns:
    coord: numpy 1d array of floats, the wrapped coordinates such that they lie within the cubic box.
    '''
    return np.mod(r, L)


import math
import numpy as np
import scipy as sp
from scipy.constants import  Avogadro

def dist(r1, r2, L):
    '''Calculate the minimum image distance between two atoms in a periodic cubic system.
    Parameters:
    r1 : The (x, y, z) coordinates of the first atom.
    r2 : The (x, y, z) coordinates of the second atom.
    L (float): The length of the side of the cubic box.
    Returns:
    float: The minimum image distance between the two atoms.
    '''
    dr = r1 - r2
    dr = dr - L * np.round(dr / L)
    return np.sqrt(np.sum(dr**2))@

Now implement the next step.
STEP DESCRIPTION:
@Minimum Image Vector Function

Implementing Python function named `dist_v` that calculates the minimum image vector between two atoms in a periodic cubic system.@

BACKGROUND:
@Background:
The function should implement the minimum image convention, which is used in molecular dynamics simulations to consider the shortest distance between periodic images of particles.@

Complete the function below. Output the full function including the imports and the 'def' line, no markdown fences, no explanation.

@import math
import numpy as np
import scipy as sp
from scipy.constants import  Avogadro

def dist_v(r1, r2, L):
    '''Calculate the minimum image vector between two atoms in a periodic cubic system.
    Parameters:
    r1 : The (x, y, z) coordinates of the first atom.
    r2 : The (x, y, z) coordinates of the second atom.
    L (float): The length of the side of the cubic box.
    Returns:
    float: The minimum image distance between the two atoms.
    '''@
\end{userbox}

\subsection{Solutions Found by \ours{}}
\label{app:examples}

\Cref{fig:app-tok-humaneval_77,fig:app-tok-mbpp_182,fig:app-tok-game24_65,fig:app-tok-cube_59pair,fig:app-tok-scicode_77} illustrate solutions found by \ours{} on the five benchmarks.
Each solution is visualized at the token level, with individual tokens separated by thin light-gray vertical lines.
Blue denotes top-1 tokens and red denotes non-top-1 tokens, with darker shading within each color indicating lower conditional probabilities.
For each non-top-1 token, the accompanying table reports the selected token, its conditional probability and rank in the LLM's next-token distribution, and the corresponding top-1 token.

The examples show the main advantage of \ours{}: it finds correct solutions that contain tokens to which the LLM assigns a very low probability, e.g., $8.5\times10^{-5}$ on MBPP (\Cref{fig:app-tok-mbpp_182}) and $6.3\times10^{-9}$ on SciCode (\Cref{fig:app-tok-scicode_77}), tokens that greedy decoding never selects and sampling only rarely.
They also show how the search depends on the bias provided by the LLM: for HumanEval, MBPP, Game of 24, and Rubik's Cube, we compare the solutions to the same problem found with Qwen3-4B/32B, which can differ substantially in the number and probabilities of their non-top-1 tokens and in the token cost of finding them (e.g., 28{,}124 versus 314 tokens on HumanEval problem 77).
For SciCode, the example additionally shows how the solutions to earlier sub-problems are reused in a later one.

\label{app:ex-code}
\label{app:ex-plan}
\noindent\begin{minipage}{\linewidth}
\centering
\captionsetup{type=figure}
\includegraphics{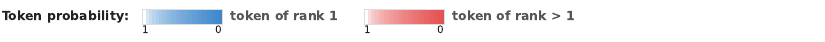}\\[2pt]
\begin{subfigure}{\linewidth}
\centering
\includegraphics{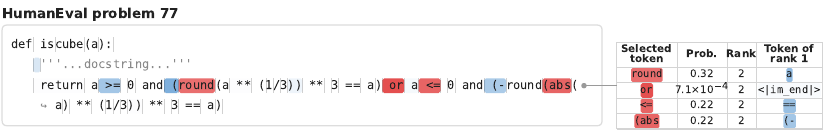}
\caption{Qwen3-4B}
\end{subfigure}\\[4pt]
\begin{subfigure}{\linewidth}
\centering
\includegraphics{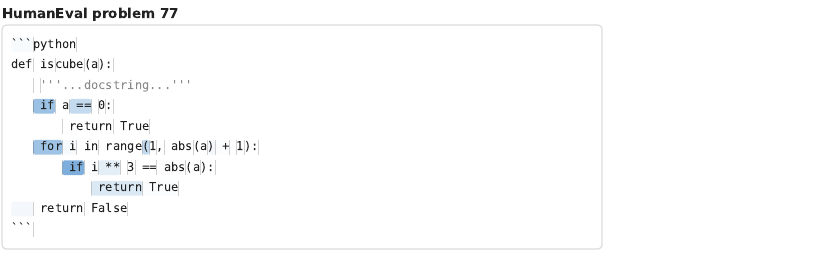}
\caption{Qwen3-32B}
\end{subfigure}
\caption{\textbf{Solutions found by \ours{} for HumanEval problem 77.} The task is to determine whether an integer is the cube of some integer. The solution found with Qwen3-4B (a) computes the cube root of the integer, rounds it, and checks whether the cube of the result is the integer again; it contains four non-top-1 tokens. The solution found with Qwen3-32B (b) instead tries every integer $i$ up to $|a|$ and checks whether $i^3 = |a|$; it contains only top-1 tokens. Finding these solutions took \ours{} 28{,}124 and 314 tokens, respectively.
}
\label{fig:app-tok-humaneval_77}
\end{minipage}
\vspace{1em}

\noindent\begin{minipage}{\linewidth}
\centering
\captionsetup{type=figure}
\includegraphics{figs/token_prob_legend.pdf}\\[2pt]
\begin{subfigure}{\linewidth}
\centering
\includegraphics{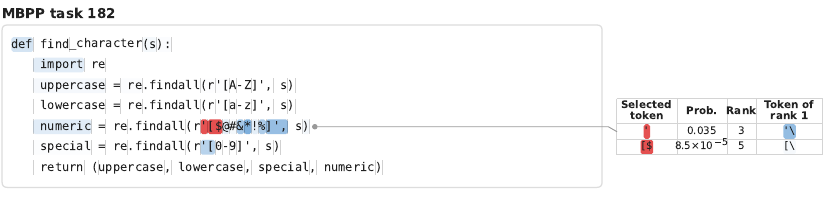}
\caption{Qwen3-4B}
\end{subfigure}\\[4pt]
\begin{subfigure}{\linewidth}
\centering
\includegraphics{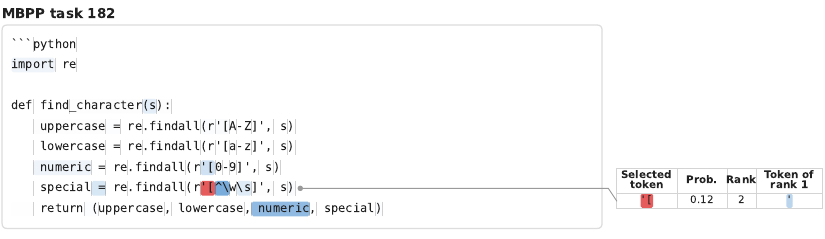}
\caption{Qwen3-32B}
\end{subfigure}
\caption{\textbf{Solutions found by \ours{} for MBPP problem 182.} The task is to extract uppercase letters, lowercase letters, digits, and special characters using regular expressions. The solution found with Qwen3-4B (a) contains two non-top-1 tokens ranked third and fifth by the LLM, with the latter having a conditional probability of $8.5\times10^{-5}$. The solution found with Qwen3-32B (b) contains only one non-top-1 token, ranked second.
Finding these solutions took \ours{} 271{,}715 and 431 tokens, respectively.
}
\label{fig:app-tok-mbpp_182}
\end{minipage}
\vspace{1em}

\noindent\begin{minipage}{\linewidth}
\centering
\captionsetup{type=figure}
\includegraphics{figs/token_prob_legend.pdf}\\[2pt]
\begin{subfigure}{\linewidth}
\centering
\includegraphics{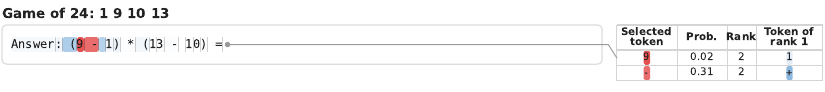}
\caption{Qwen3-4B}
\end{subfigure}\\[4pt]
\begin{subfigure}{\linewidth}
\centering
\includegraphics{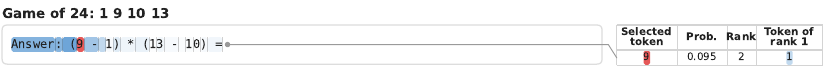}
\caption{Qwen3-32B}
\end{subfigure}
\caption{\textbf{Solutions found by \ours{} for a Game of 24 puzzle.} Given the numbers 1, 9, 10, and 13, \ours{} finds the same arithmetic expression, $(9-1)\times(13-10)$, with Qwen3-4B (a) and Qwen3-32B (b), consuming 700 and 256 tokens, respectively. Despite yielding the same expression, the two outputs contain two and one non-top-1 tokens, respectively.}
\label{fig:app-tok-game24_65}
\end{minipage}
\vspace{1em}

\noindent\begin{minipage}{\linewidth}
\centering
\captionsetup{type=figure}
\includegraphics{figs/token_prob_legend.pdf}\\[2pt]
\begin{subfigure}{\linewidth}
\centering
\includegraphics{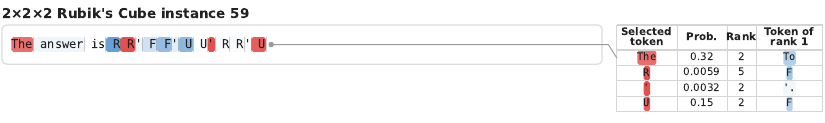}
\caption{Qwen3-4B}
\end{subfigure}\\[4pt]
\begin{subfigure}{\linewidth}
\centering
\includegraphics{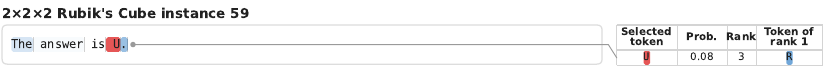}
\caption{Qwen3-32B}
\end{subfigure}
\caption{\textbf{Solutions found by \ours{} for Rubik's Cube instance 59.} The solutions found with Qwen3-4B (a) and Qwen3-32B (b) contain four and one non-top-1 tokens, respectively. The nine-move solution of (a) is equivalent to the single-move solution \texttt{U} of (b), as the redundant moves cancel out. Finding these solutions took \ours{} 14{,}414 and 9 tokens, respectively.}
\label{fig:app-tok-cube_59pair}
\end{minipage}
\vspace{1em}

\label{app:ex-sci}
{\centering\includegraphics{figs/token_prob_legend.pdf}\par}\nopagebreak\vspace{2pt}
{\centering\includegraphics{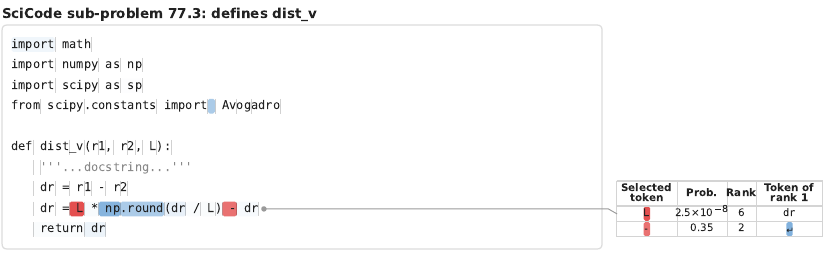}\par}\vspace{4pt}
{\centering\includegraphics{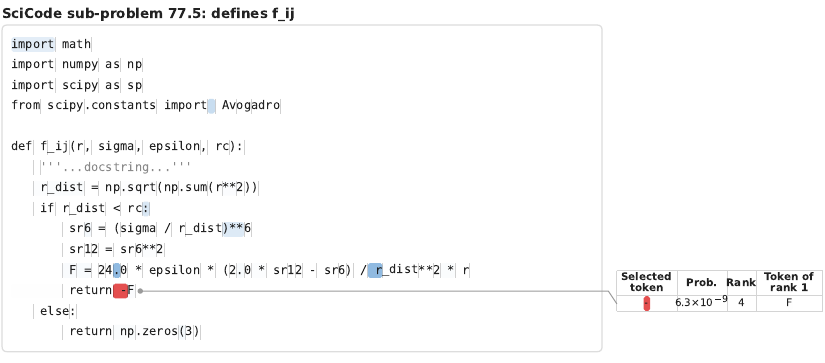}\par}\vspace{4pt}
\noindent\begin{minipage}{\linewidth}
\centering
\includegraphics{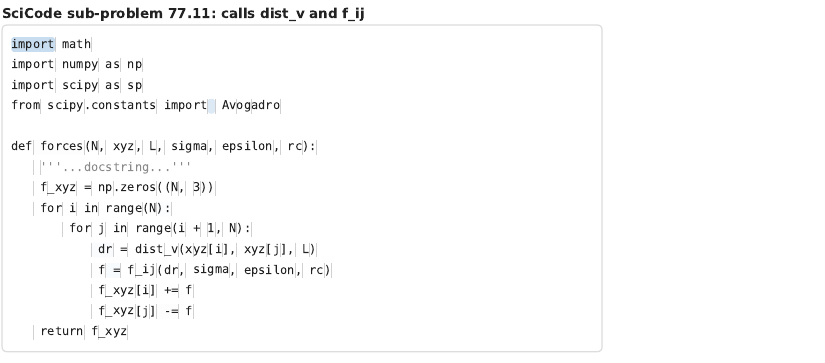}
\captionof{figure}{\textbf{Solutions found by \ours{} with Qwen3.8-27B for three related SciCode sub-problems.} Sub-problems 77.3, 77.5, and 77.11 belong to the same molecular dynamics problem. The solutions to the first two sub-problems define the functions \texttt{dist\_v} and \texttt{f\_ij} and contain non-top-1 tokens with conditional probabilities as low as $2.5\times10^{-8}$ and $6.3\times10^{-9}$, respectively. The solution to sub-problem 77.11 reuses both previously discovered functions and consists entirely of top-1 tokens.}
\label{fig:app-tok-scicode_77}
\end{minipage}
\vspace{1em}

\FloatBarrier

\end{document}